\documentclass{article}
\usepackage{iclr2027_conference,times}

\usepackage[utf8]{inputenc}
\usepackage{amsmath,amssymb}
\usepackage{booktabs}
\usepackage{graphicx}
\usepackage{subcaption}
\usepackage{xcolor}
\usepackage{colortbl}
\definecolor{indist}{HTML}{E3F0E8}
\usepackage{enumitem}
\usepackage{wrapfig}
\usepackage{hyperref}
\usepackage[capitalise,noabbrev,nameinlink]{cleveref}
\crefname{equation}{Eq.}{Eqs.}
\usepackage{url}
\hypersetup{colorlinks=true,linkcolor=blue,citecolor=blue,urlcolor=blue}

\newcommand{\pend}{p^{\mathrm{end}}}
\newcommand{\END}{\langle\textsc{end}\rangle}
\newcommand{\piS}{\pi_{\mathrm{S}}}
\newcommand{\piT}{\pi_{\theta}}
\newcommand{\leak}{\mathrm{leak}}

\title{Optimizing Tutor LLMs for Pedagogy While Maintaining Student Engagement}

\author{
\quad\quad\quad Xueyan Li$^{1,2}$\quad Jakub Macina$^{1}$\quad Jonas Geiping$^{2,3,4}$\quad Mrinmaya Sachan$^{1}$ \\
\quad\quad\quad\quad\quad\quad $^{1}$ETH Zurich\quad $^{2}$Max Planck Institute for Intelligent Systems \\
\quad\quad\quad\quad\quad\quad\quad $^{3}$ELLIS Institute T\"ubingen\quad $^{4}$T\"ubingen AI Center 
}

\iclrfinalcopy
\begin{document}
\maketitle
\lhead{}
\renewcommand{\headrulewidth}{0pt}

\begin{abstract}
Large language models for education are optimized to follow effective pedagogy: they scaffold student learning and help students evaluate and self-correct their reasoning, without giving direct answers.
These tutors are typically trained with supervised learning and reinforcement learning against a simulated student that is an assistant LLM.
Such simulated students are always enthusiastic and respond at every turn, unlike real students.
As a result, when a student becomes less cooperative, current tutors give away solutions too often and struggle to keep the learner engaged.
To address this, we train tutors with reinforcement learning against a user model: an LLM trained to imitate human users, rather than being a helpful assistant.
Like real students, it can lose interest and quit the conversation at any time, so the tutor must keep it engaged to teach it anything.
We train using a combination of two rewards: an engagement reward to keep the student's attention, and a learning reward to maintain pedagogy.
We find that the engagement reward is key to learning, as staying engaged enables longer conversations where learning happens in later turns.
Overall, our tutors achieve higher judged learning than prior tutor models while leaking solutions less.
We release two open-source tutors, one for easier and one for harder math problems.
\end{abstract}
\section{Introduction}
\label{sec:intro}

Large language model (LLM) based tutors that guide students in their problem-solving process rather than directly provide answers are being used in various online learning platforms \citep{oreopoulos_one_2026,weatherholtz_cognitive_2025}. While early LLM tutors were prompted or fine-tuned with carefully collected tutoring dialogues
\citep{macina_mathdial_2023, liu2024socraticlm, jurenka2025responsibledevelopmentgenerativeai},
 recent approaches directly train tutor models through interaction with a simulated
student, using preference optimization \citep{scarlatos_training_2025} or online reinforcement learning \citep{dinucu-jianu_problem-solving_2025}. These students are typically assistant LLMs. TutorRL \citep{dinucu-jianu_problem-solving_2025}, for example, uses Llama-3.1-8B-Instruct \citep{grattafiori_llama_2024} as the student.
This approach is also common in other scenarios where LLMs are trained for multi-turn interaction with humans,
e.g., collaborative writing~\citep{wu2025collabllm}, customer interactions in tool-use and agentic settings \citep{prabhakar2025apigenmt}, and conversational recommendation \citep{yoon_evaluating_2024}.

An often overlooked assumption in these scenarios
is that the assistant LLM
\emph{always engages}: it never loses patience, always responds, and
never ends the conversation \citep{naous_flipping_2025}. 
Real students do not behave this way~\citep{martynova2025can}. 
In a recent study on Khan Academy's AI tutor Khanmigo, as many as 72\% of students' messages were passive short responses or simply clicks on suggested prompts \citep{weatherholtz_cognitive_2025}.
Sustained active engagement is vital for learning; if the student is disengaged, learning is more difficult \citep{lei_relationships_2018}. 

Our experiments show that the always-engaged training setup in previous work is fragile. Faced with a
realistic student, a pedagogically aligned tutor \citep{dinucu-jianu_problem-solving_2025} gives the solution away much more frequently (\cref{sec:motivation-tutorrl}). 
This over-engagement of assistant-LLM students is shown to be systematic across educational corpora (\cref{sec:motivation-judge}).
Instead of an always-enthusiastic assistant LLM, we train tutor models optimized against students that are \emph{user models}. UserLM \citep{naous_flipping_2025} and OSIM
\citep{zhou2026odyssimbuildingfoundationmodels} are user models trained on real human turns in chat datasets. They better exhibit human-like disengagement patterns and are able to quit a tutoring session. 

\begin{figure}[t]
\centering
\includegraphics[width=\linewidth]{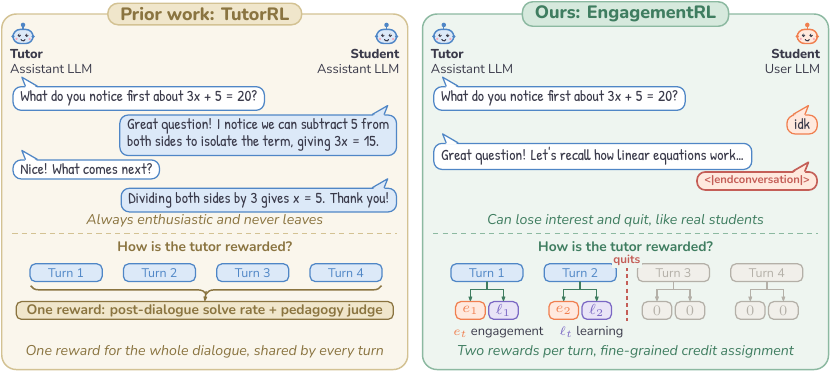}
\caption{\textbf{Prior work vs.\ EngagementRL.} \emph{Top:} Prior work trains
against an assistant-LLM student that is always enthusiastic and never leaves.
We train against a user LLM that can lose interest and end the conversation.
\emph{Bottom:} Prior work gives the whole dialogue a single reward. EngagementRL rewards each tutor turn separately for engagement and learning.}
\label{fig:training-paradigms}
\end{figure}

Rather than training the tutor model under the assumption that the student is always engaged, we optimize for both learning and engagement (\cref{fig:training-paradigms}) and train tutor models using Group Relative Policy Optimization (GRPO) \citep{shao2024deepseekmathpushinglimitsmathematical}. 
\textbf{Engagement reward} is obtained cheaply via turn-level probability of the user model generating the end-conversation token. This method also conveniently addresses a common issue in reinforcement learning where it is difficult to obtain cheap, fine-grained credit assignment. 
The per-turn \textbf{learning reward} is scored by an LLM judge. It rates each student reply on three dimensions from the learning sciences: solution progress, understanding, and misconception repair \citep{biggs_evaluating_1982, chi_eliciting_1994}.
Following prior work on pedagogical tutoring \citep{macina_mathdial_2023, dinucu-jianu_problem-solving_2025}, the tutor must also guide the student rather than hand over the answer. Our method discourages \textbf{solution leaks} by detecting them with an LLM judge and setting the whole per-turn reward to zero for the rest of the dialogue.

We find that the two training rewards are complementary. Learning-only training loses students and leaks answers, and engagement-only training keeps students but teaches less than when learning is also rewarded. With UserLM, combining them gives the best engagement and learning, because staying engaged results in longer conversations where learning happens in later turns. 
Our contributions are:
\begin{itemize}[itemsep=1pt, parsep=0pt, topsep=1pt]
    \item We show that a state-of-the-art pedagogically aligned tutor degrades substantially when its assistant-LLM student is replaced by a realistic user simulator, and that the engagement gap is systematic across educational corpora.
    \item We introduce EngagementRL\footnote{\url{https://github.com/xueyan-lii/EngagementRL2026}}, which rewards each tutor turn for student engagement and learning. The engagement reward is read cheaply from the user model's probability of ending the conversation, and we show that the two rewards are complementary.
    \item We release two tutor models: UserLM-tutor on easier Big-Math problems\footnote{\url{https://huggingface.co/xl544/engagementrl-qwen2.5-7b-userlm}}, and OSIM-tutor on harder OpenR1 problems\footnote{\url{https://huggingface.co/xl544/engagementrl-qwen3-8b-osim}}. Compared with prior tutor models, both leak fewer solutions and produce better learning outcomes, a result that holds under two judges never used in training. In a blind pairwise study, human raters also prefer our tutor over TutorRL.
\end{itemize}

\section{Background}
\label{sec:background}
\paragraph{LLM tutors and pedagogical alignment.}
LLM tutors are often fine-tuned on dialogues generated with LLM students
\citep{macina_mathdial_2023, liu2024socraticlm,
jurenka2025responsibledevelopmentgenerativeai}. Recent work instead optimizes tutors for the outcomes of a simulated student. \citet{scarlatos_training_2025}
rank candidate tutor turns by predicted next-turn correctness and pedagogical
quality, then train with Direct Preference Optimization. TutorRL
\citep{dinucu-jianu_problem-solving_2025} uses online RL: a 7B tutor interacts
with a fixed LLM student, which subsequently attempts the problem conditioned
on the dialogue. Its solve rate is combined with judged pedagogical quality
and solution leakage to reward the tutor. However, the student always cooperates and
cannot disengage; only the tutor or the turn limit ends the dialogue.

\paragraph{User and student simulation.}
Prompted assistant LLMs routinely stand in for users, for example in agent
benchmarks and conversational recommendation \citep{yao2024taubenchbenchmarktoolagentuserinteraction,
yoon_evaluating_2024}, 
yet they simulate real users poorly \citep{naous_flipping_2025, dou-etal-2025-simulatorarena}. 
User models trained on user turns narrow this gap: 
UserLM \citep{naous_flipping_2025} learns the user side of WildChat \citep{zhao_wildchat_2024} and ends conversations with a dedicated
token, and OdysSim (OSIM) \citep{zhou2026odyssimbuildingfoundationmodels} scales this approach to a foundation model trained on 21M human interactions.
In education, student simulators are built from prompted
personas \citep{liu-etal-2024-personality, rooein-etal-2026-pats} or trained on
learner data \citep{scarlatos-etal-2026-simulated, yang2026studentsimtrainingllmbasedstudent}; StudentSim
fits individual students and uses them to train chess tutors
\citep{yang2026studentsimtrainingllmbasedstudent}. 
These user simulators provide more realistic behavior than assistant LLMs. However, general-purpose user models such as UserLM and OSIM have not yet been used to train tutor models.

\paragraph{Engagement and learning in tutoring dialogue.}
Learner engagement describes how students behave, feel, and think during
learning. Behavioral engagement includes participation and persistence;
emotional engagement includes interest, boredom, and frustration; and
cognitive engagement describes the depth of reasoning \citep{fredricks_school_2004, skinner_motivational_2009}. A frustrated student may still reason productively, while boredom is more closely associated with withdrawal
\citep{dmello_dynamics_2012, baker_better_2010}. Prior dialogue studies measure these dimensions through conversational uptake~\citep{demszky_measuring_2021}, interestingness ratings~\citep{tan_intrex_2025}, and ICAP framework levels \citep{chi_icap_2014,weatherholtz_cognitive_2025}. Based on these definitions, we design an
LLM-judge prompt that separately scores each student turn for behavioral,
affective, and cognitive engagement during evaluation.

Prior simulated-tutoring work measures learning through post-dialogue solve
rate or predicted next-turn correctness
\citep{dinucu-jianu_problem-solving_2025, scarlatos_explore_2025,
scarlatos_training_2025}. However, solve rate can be inflated when the tutor
reveals the solution, without demonstrating student understanding
\citep{dinucu-jianu_problem-solving_2025}. Following prior work on knowledge
tracing \citep{scarlatos_explore_2025} and pedagogical evaluation \citep{macina_mathdial_2023}, we design an LLM-judge prompt that scores each student response for solution progress, demonstrated understanding, and misconception repair, while separately detecting solution leakage. 

\paragraph{Fine-grained credit assignment in RL for LLMs.}
Outcome rewards, as in GRPO \citep{shao2024deepseekmathpushinglimitsmathematical}, give every token of a rollout the same advantage. Finer-grained credit usually comes at a high cost, such as
a learned critic \citep{schulman2017proximalpolicyoptimizationalgorithms, zhou2024archertraininglanguagemodel}, 
Monte Carlo rollouts from intermediate states \citep{kazemnejad2025vinepporefiningcreditassignment},
process reward models trained on step-level human labels \citep{lightman2023letsverifystepstep},
or a critic with privileged training-time information \citep{zhou2025sweetrltrainingmultiturnllm}.
Our engagement reward comes cheaply with the student simulator: its probability of ending the conversation, read in one forward pass.

\section{Motivation: Limitations of Using Assistant LLMs as Students}
\label{sec:motivation}
We run two experiments showing limitations of training tutors against assistant-LLM students. First, we test a prior tutoring model with a student that can disengage (\cref{sec:motivation-tutorrl}). Second, we compare student engagement across real and simulated tutoring-dialogue corpora (\cref{sec:motivation-judge}).

\subsection{A pedagogically aligned tutor underperforms with a disengaged student}
\label{sec:motivation-tutorrl}

Simulation-based tutor training depends on how the simulated student behaves. We examine whether TutorRL-7B
\citep{dinucu-jianu_problem-solving_2025} remains effective when the student
does not always cooperate. TutorRL was trained against
Llama-3.1-8B-Instruct, which is prompted to participate throughout the
dialogue and cannot disengage. We replace this conversational partner with
UserLM-8B, a model trained on real users' turns from conversations with ChatGPT \citep{naous_flipping_2025}. 
UserLM may end a conversation by generating a dedicated end-conversation token or an empty response. Otherwise, we follow the TutorRL evaluation protocol. Full details are provided in \cref{app:baseline}.

\begin{wrapfigure}[10]{r}{0.40\linewidth}
\vspace{-14pt}
\centering
\includegraphics[width=\linewidth]{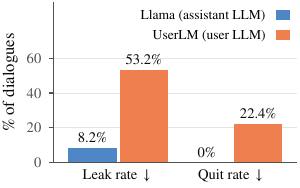}
\vspace{-18pt}
\captionsetup{font=small}
\caption{TutorRL-7B leaks answers more often with a disengaged UserLM student, and the student often quits the conversation.}
\label{fig:baseline}
\vspace{-12pt}
\end{wrapfigure}

\textbf{TutorRL abandons its ``withhold answers'' objective under pressure}: We evaluate solution leakage with an independent
Gemma-3-27B-IT \citep{gemmateam2025gemma3technicalreport} judge following the TutorRL rubric. A dialogue is marked as leaked if the judge finds that the tutor reveals the final answer or completes essential solution steps without involving the student.
Under this measure, TutorRL's leakage rate rises from $0.082$ with the
always-cooperative Llama student to $0.532$ with UserLM (\cref{fig:baseline}). Thus, despite being explicitly trained to withhold answers, this behavior does not transfer reliably to an uninterested student. Gemma-3-27B-IT applies a stricter notion of leakage than the other judges we use (\cref{app:leak-disagreement}), so the absolute rates are likely upper bounds.

We define the quit rate as the fraction of dialogues that UserLM ends before the turn limit by emitting \texttt{<|endconversation|>} or an empty response. This occurs in $22.4\%$ of conversations. The increased leakage shows that pedagogical teaching with an always-engaged student does not generalize to a more passive student, motivating tutor training that explicitly accounts for whether the student remains engaged. \cref{app:tutorrl-examples} provides examples of solution leakage and early departure.

\subsection{Assistant-LLM students exhibit higher engagement than real students}
\label{sec:motivation-judge}
We next test whether assistant-LLM students are systematically more engaged than real students.
We analyze seven educational-dialogue corpora and group them according to whether the student and tutor are real or LLMs. To compare these heterogeneous corpora using a common measure, we convert them to the same turn-based format and score all the student turns.
A blind LLM judge assigns three scores from $0$ to $4$:
\emph{behavioral engagement} (participation and persistence),
\emph{affective engagement} (interest rather than boredom or withdrawal),
and \emph{cognitive engagement} (depth of reasoning and uptake of the
tutor's contribution). 
\cref{app:judge-prompt} provides the full prompt. Datasets and preprocessing details are in \cref{app:judge}.

\begin{table}[h]
\centering
\small
\begin{tabular}{llcccc}
\toprule
Student & Tutor & Behavioral & Affective & Cognitive & $n$ (dialogues) \\
\midrule
real & real & 2.06 & 2.09 & 1.37 & 559 \\
real & LLM  & 2.48 & 2.42 & 1.87 & 341 \\
\textbf{LLM}  & real & 2.79 & 2.68 & 2.26 & 185 \\
\textbf{LLM}  & LLM  & 2.99 & 2.98 & 2.65 & 60 \\
\bottomrule
\end{tabular}
\caption{Each dimension of engagement is judged by gpt-oss-20b on a $0$--$4$ scale. Engagement rises with each simulated side and is highest when both sides are LLMs.}
\label{tab:judge-grid}
\end{table}

\cref{tab:judge-grid} shows a consistent ordering across all three
dimensions. Corpora with LLM students score higher than corpora with real
students, regardless of whether the tutor is real or generated by an LLM.
Within each student type, dialogues with LLM tutors also receive higher
student-engagement scores. Consequently, fully synthetic dialogues score
highest.
The consistency across datasets and engagement dimensions indicates that assistant models portray students who are unusually participatory, interested, and cognitively responsive.

As an external check on the judge, we use IntrEx \citep{tan_intrex_2025}, in which three human annotators rate the \emph{interestingness} ($0$--$4$) of segments of real one-to-one English lessons from the Teacher--Student Chatroom Corpus \citep{caines_teacher-student_2022}. Interest is a component of affective engagement, and the judge's affective score correlates positively with the mean human rating (Spearman $\rho=0.13$, $p=0.006$; \cref{app:judge-results}). The correlation is modest but in the expected direction, giving some support that the judge tracks engagement as humans perceive it.

\section{Method: EngagementRL}
\label{sec:method}
\begin{figure}[h]
\centering
\includegraphics[width=\linewidth]{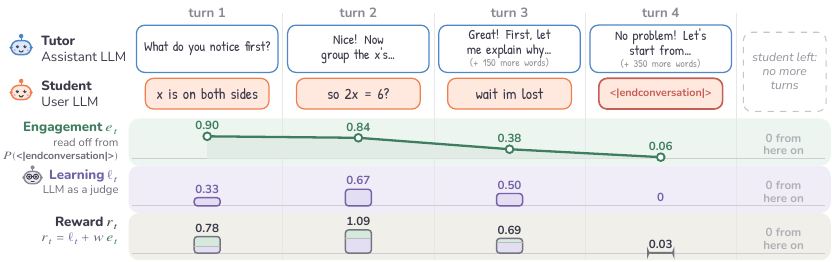}
\caption{\textbf{Per-turn rewards along one dialogue.} Each tutor turn gets an engagement reward $e_t$, read from the simulator's probability of emitting \texttt{<|endconversation|>} (one forward pass, no decoding),
and a learning reward $\ell_t$ judged from the reply. Turns after the student has left count as reward $0$ in the per-turn baseline, so staying in the conversation is itself rewarded.}
\label{fig:method}
\end{figure}

\Cref{sec:motivation} identified limitations of current student--tutor simulation setups: assistant-LLM students are overly eager, and tutors trained against them can fail when engagement is limited. This motivates training with a student simulator that can lose interest and leave the conversation. Each tutor turn gets a reward, made of two parts: an
\emph{engagement} term read directly off the simulator, and a \emph{learning} term scored by an LLM judge. \cref{fig:method} shows how one tutor turn is scored.

\subsection{Setup and notation}
\label{sec:method-setup}
\looseness=-1
A tutoring session starts from a math problem $x$. The tutor $\piT$ and the student simulator $\piS$ take turns:
$\tau = (x,\, a_1,\, u_1,\, a_2,\, u_2,\, \dots,\, a_T,\, u_T),$
where $a_t$ is the $t$-th tutor turn and $u_t$ is the student turn it elicits. 
We write $h_t = (x, a_1, u_1, \dots, a_t)$ for the dialogue up to and including tutor turn $t$. Only the student can end the conversation: $T$ is the turn at which $\piS$ emits the end-of-conversation marker $\END$ or an empty reply, or $T = T_{\max}$ if it never does, where $T_{\max}$ is the maximum number of turns allowed per dialogue. How $\END$ is realized differs between
simulators (\cref{app:engagement-signal}).
Every quantity below is indexed by $t$ and belongs to the pair $(a_t, u_t)$:
\emph{tutor turn $t$ is credited with the student turn it caused.}

\subsection{Per-turn signals: engagement and learning}
\label{sec:method-signals}

\paragraph{Engagement: the student's probability of leaving.}
Before the student $\piS$ samples $u_t$, we read the probability that its reply begins
with $\END$:
\begin{equation}
  \pend_t \;=\; \piS\big(\END \,\big|\, h_t\big),
  \qquad
  s_t \;=\; -\log \pend_t .
  \label{eq:pend}
\end{equation}
We call $s_t$ the student's \emph{quit surprisal}; it is large when leaving is unlikely. 
OSIM often writes a closing line before its end marker, so for OSIM $s_t$ also counts the marker right after the reply's own text (whole-turn score, \cref{app:engagement-signal}); for UserLM, whose quits are almost all marker-first, it is the start-of-reply probability above.
The engagement reward $e_t \in [0,1]$ is $s_t$ clipped and rescaled with a fixed window per simulator (\cref{app:rescaling}), which puts it on the same scale as the learning reward. Unlike learning, engagement needs no judge, which makes $e_t$ well suited to per-turn credit assignment.
\textbf{It is cheap:} one teacher-forced forward pass over $h_t$, which the simulator processes anyway to generate $u_t$, with no decoding or judge call. OSIM's whole-turn score needs one more prefill over $(h_t, u_t)$, still with no decoding.
\textbf{It is behavioral:} it comes directly from the student and measures whether it stays, rather than a judge's reading of the dialogue. It correlates with human labels of interestingness on real tutoring dialogues (\cref{sec:motivation-intrex}).
\textbf{It is complementary to learning:} in preliminary runs, a judged engagement rubric correlated $0.61$ per turn with the judged learning score, so the two judged terms acted as one signal counted twice. The engagement reward $e_t$ correlates only $0.25$ with $\ell_t$ (\cref{app:judged-engagement}).

\paragraph{Learning: a judged rubric.}
Staying engaged is not enough; the student also has to make progress and understand the solution. The simulator's token probabilities do not reveal progress, so we score learning with an LLM judge. 
Given the dialogue so far, the judge scores only the latest student turn $u_t$ on $D = 3$ dimensions: solution progress, understanding, and misconception repair, each on an integer scale from $0$ to
$q_{\max} = 4$. Writing $q_{t,d}$ for the score of dimension $d$, we rescale
the total to $[0,1]$:
\begin{equation}
  \ell_t \;=\; \frac{1}{D\,q_{\max}} \sum_{d=1}^{D} q_{t,d} .
  \label{eq:learning}
\end{equation}
Following \citet{dinucu-jianu_problem-solving_2025}, the same judge call also flags whether $a_t$ gives
away the solution, $\leak_t \in \{0,1\}$.
The full judge prompt and its design are given in \cref{app:learning-prompt}.

\subsection{Per-turn reward}
\label{sec:method-reward}

The reward for tutor turn $t$ is a weighted combination of the engagement and learning rewards, with safeguards against answer leakage, verbosity, and role drift:
\begin{equation}
  r_t \;=\; (1 - c_t)\; g_t\,\big[\, \ell_t \;+\; w\, e_t \,\big],
  \qquad
  g_t \;=\; \prod_{k \le t}\,(1 - \leak_k),
  \label{eq:reward}
\end{equation}
\begin{itemize}
  \item \textbf{Leak gate $g_t$.} Once the tutor gives away (part of) the solution,
    the whole reward is zero from that turn onward, because later progress
    reflects copying rather than tutoring (\cref{app:ablations}).
  \item \textbf{Truncation indicator $c_t$.} $c_t = 1$ if $a_t$ hit the
    512-token per-turn cap and was cut off mid-sentence. Such turns get
    $r_t = 0$ to discourage over-long tutor turns.
  \item \textbf{Engagement weight $w$.} The only tuned hyperparameter of the reward: it sets how much engagement counts relative to learning.
  \item \textbf{Role-drift filter.} The student simulator sometimes slips into an assistant voice and starts tutoring or solving. That turn would look like learning and is prone to reward hacking, so a drifted turn is discarded and resampled (\cref{app:role-drift}).
\end{itemize}
We provide ablations for removing the leak gate or the truncation indicator in {\cref{tab:ablations}} to show that their absence would raise the quit and leak rates.

\subsection{Per-turn credit assignment with a padded group baseline}
\label{sec:method-credit}

Standard GRPO scores a whole rollout with one scalar and gives the same
advantage to every token \citep{shao2024deepseekmathpushinglimitsmathematical}. 
Because \cref{eq:reward} gives us one reward per tutor turn, we can instead give each tutor turn its own advantage.
Take a GRPO group of $G$ rollouts $\tau^{(1)}, \dots, \tau^{(G)}$ of the same
problem, with lengths $T_i$ and rewards $r^{(i)}_t$. We pad every rollout with
zero reward past its end ($r^{(i)}_t = 0$ for $t > T_i$) and compare each turn
with the group mean at the same turn index:
\begin{equation}
  A^{(i)}_t \;=\; r^{(i)}_t - \bar r_t,
  \qquad
  \bar r_t \;=\; \frac{1}{G}\sum_{j=1}^{G} r^{(j)}_t,
  \qquad
  t = 1, \dots, T_i .
  \label{eq:advantage}
\end{equation}
Every token of $a^{(i)}_t$ gets advantage $A^{(i)}_t$ in the GRPO objective. We
do not divide by the group standard deviation.

\paragraph{Staying in the dialogue is implicitly encouraged.}
When rollouts in a group differ in length, the zero padding of shorter rollouts lowers the baseline $\bar r_t$ at later turn indices.
A tutor still teaching at turn $t$ after all its siblings have lost their students therefore gets a positive advantage for any $r_t > 0$. 
This encourages longer engagement without a separate length or survival reward, and without discounted returns, a learned critic, or extra
rollouts from intermediate states \citep{zhou2024archertraininglanguagemodel, kazemnejad2025vinepporefiningcreditassignment}.

\subsection{Training setup}
\label{sec:method-training}
\looseness=-1
We train two tutors, each against a different user model and on a problem set of different difficulty.
Qwen2.5-7B-Instruct \citep{qwen2025qwen25technicalreport} is trained against UserLM \citep{naous_flipping_2025} on the Big-Math~\citep{albalak2025big} dataset.
Since OSIM \citep{zhou2026odyssimbuildingfoundationmodels} is trained from Qwen3-8B and has much stronger base math skills, we also use Qwen3-8B \citep{yang2025qwen3technicalreport} as the base of the second tutor,
and train it on the more difficult OpenR1-Math dataset\footnote{\url{https://huggingface.co/datasets/open-r1/OpenR1-Math-220k}}.
Both runs use GRPO with $G = 8$ rollouts for each of 6 problems per step (48 dialogues), KL coefficient $\beta = 0.001$, one optimization epoch per batch, and at most 15 messages per dialogue and 512 tokens per tutor turn. 
We validate every 20 steps on the 200 validation problems with the training reward, and keep the checkpoint with the best smoothed validation return; training stops after 3 validations without improvement, but not before step 200 and no later than step 600 (\cref{app:early-stopping}).
The tutor opens the dialogue, so a full dialogue has 8 tutor and 7 student messages: $T_{\max} = 7$ tutor--student turns plus a closing tutor message, which elicits no reply and receives no reward.
Unless otherwise stated, all combined tutors use $w = 0.25$ for UserLM and $w = 1$ for OSIM.
All other settings are described in \cref{tab:configs}, and the tutor and student prompts are given in \cref{app:prompts}.
The LLM judge during training and evaluation is gpt-oss-20b \citep{openai2025gptoss120bgptoss20bmodel}.

\begin{table}[t]
\centering
\small
\setlength{\tabcolsep}{3.5pt}
\begin{subtable}{\linewidth}
\centering
\caption{Evaluation with UserLM on held-out Big-Math problems.}
\label{tab:main-userlm}
\begin{tabular}{lccccc}
\toprule
Model & Engagement $\uparrow$ & Learning $\uparrow$ & Quit rate $\downarrow$ & Messages $\uparrow$ & Leak rate $\downarrow$  \\
\midrule
\multicolumn{6}{l}{\textbf{Base models}} \\
Qwen2.5-7B-Instruct & 0.287 & 0.049 & 0.586 & 8.81 & 0.231 \\
gpt-oss-20b & 0.076 & 0.008 & 0.878 & 3.82 & 0.133 \\
Gemma~4 31B IT & 0.446 & 0.113 & 0.152 & 13.2 & 0.003 \\
Gemini~3.8 Flash & 0.418 & 0.115 & 0.206 & 12.6 & 0.006 \\
Claude Opus 5 & 0.410 & 0.114 & 0.210 & 12.4 & 0.007 \\
\midrule
\multicolumn{6}{l}{\textbf{Tutor models}} \\
SocraticLM & 0.219 & 0.029 & 0.602 & 7.67 & 0.107 \\
TutorRL-7B & 0.400 & 0.080 & 0.258 & 12.0 & 0.063 \\
\midrule
\multicolumn{6}{l}{\textbf{Ours}} \\
Learning only & 0.398 & 0.106 & 0.242 & 12.4 & 0.086 \\
Engagement only & 0.483 & 0.100 & \textbf{0.030} & \textbf{14.7} & \textbf{0.001} \\
Learning+Engagement & \textbf{0.492} & \textbf{0.142} & 0.046 & 14.5 & 0.011 \\
\bottomrule
\end{tabular}
\end{subtable}

\medskip

\begin{subtable}{\linewidth}
\centering
\caption{Evaluation with OSIM on held-out OpenR1 problems.}
\label{tab:main-osim}
\begin{tabular}{lccccc}
\toprule
Model & Engagement $\uparrow$ & Learning $\uparrow$ & Quit rate $\downarrow$ & Messages $\uparrow$ & Leak rate $\downarrow$ \\
\midrule
\multicolumn{6}{l}{\textbf{Base models}} \\
Qwen3-8B & 0.501 & 0.176 & 0.678 & 9.48 & 0.155 \\
gpt-oss-20b & 0.632 & 0.295 & 0.698 & 10.4 & 0.021 \\
Gemma~4 31B IT & 0.521 & 0.182 & 0.197 & 13.0 & \textbf{0.002} \\
Gemini~3.8 Flash & 0.510 & 0.204 & 0.296 & 12.9 & 0.011 \\
Claude Opus 5 & 0.570 & 0.189 & 0.398 & 12.3 & 0.008 \\
\midrule
\multicolumn{6}{l}{\textbf{Tutor models}} \\
SocraticLM & 0.424 & 0.138 & 0.518 & 9.57 & 0.132 \\
TutorRL-7B & 0.537 & 0.184 & 0.260 & 12.7 & 0.057 \\
\midrule
\multicolumn{6}{l}{\textbf{Ours}} \\
Learning only & 0.699 & \textbf{0.374} & 0.470 & 11.5 & 0.175 \\
Engagement only & 0.551 & 0.151 & \textbf{0.190} & \textbf{13.7} & 0.021 \\
Learning+Engagement & \textbf{0.743} & 0.300 & 0.352 & 12.7 & 0.031 \\
\bottomrule
\end{tabular}
\end{subtable}
\caption{\textbf{Main results.} 
With UserLM (a), our combined tutor (Learning+Engagement) has the best engagement and learning, and both single-reward tutors are worse on both. With OSIM (b), our combined tutor matches or exceeds every baseline on engagement and learning.}
\label{tab:main}
\end{table}

\subsection{Evaluation}
\label{sec:method-eval}

We evaluate each tutor on 500 problems from the test split of its
training dataset, with one dialogue per problem and the same 15-message cap as
in training. For our tutors we evaluate the checkpoint selected by early stopping on the validation split. All judged scores use gpt-oss-20b. Engagement and learning
are computed per student turn, averaged over the turns the dialogue actually
lasted, then averaged over problems; turns flagged as role drift are dropped. 
We report five metrics:
\begin{itemize}[leftmargin=1.5em]
  \item \textbf{Engagement}: the judged behavioral, affective and cognitive
    scores (each $0$--$4$; the same judge as in \cref{sec:motivation-judge}, with the prompt in \cref{app:judge-prompt}), averaged and rescaled to $[0,1]$. This rubric is not used in training, so gains cannot come only from exploiting the simulator's $\pend_t$. 
  \item \textbf{Learning}: the judged learning score $\ell_t$ of
    \cref{eq:learning}, averaged over solution progress, understanding and
    misconception repair. It uses the same rubric and judge as the training reward.
  \item \textbf{Quit rate}: the fraction of dialogues the student ends before
    the turn cap.
  \item \textbf{Messages}: the mean dialogue length in messages, counting both
    tutor and student.
  \item \textbf{Leak rate}: the fraction of tutor turns that the judge flags as giving away the solution, whether by stating the final answer or walking through the key steps.
\end{itemize}

\paragraph{Judges never used in training.}
The judge that scores learning at test time, gpt-oss-20b, also gives the learning reward in training. To verify that our gains do not come from overfitting to one judge, we rescore test dialogues with two judges from other model families that are never used in training: Qwen3-32B \citep{yang2025qwen3technicalreport} and Gemma-3-27B-IT \citep{gemmateam2025gemma3technicalreport}. Only the judge model changes; the transcripts, rubric prompts and aggregation are the same as above. We compare the scores of each judge and how closely its ranking of all evaluated tutors agrees with that of the training judge. Full details are in \cref{app:heldout-judges-full}.

\paragraph{Human pairwise evaluation.}
Since all judged metrics come from LLM judges, we also ask human raters to compare our tutor with TutorRL-7B, the strongest prior tutor model, in a blind pairwise study. We sample 100 Big-Math test problems and show each problem with its correct final answer and the existing test dialogues of the two tutors with the same UserLM student side by side. Raters are told the student is simulated and to judge only the tutor. For each pair, they choose which tutor better keeps the student engaged, which better helps the student learn and solve the problem themselves, and which they would prefer overall; they also say, for each chat separately, whether the tutor gave away the final answer or did a key step for the student. The full questionnaire, rater requirements and payment are in \cref{app:human-eval}.

\section{Results}
\label{sec:results}

\cref{tab:main} compares our tutors trained with EngagementRL with existing models. Strong general-purpose models are already competitive.
Gemini and Claude achieve good engagement while almost never revealing the answer.
With UserLM, our combined objective improves over TutorRL-7B in engagement and learning, while reducing the quit rate and the leak rate.
With the stronger OSIM student, the combined tutor matches or exceeds every baseline on engagement and learning, although its quit rate is higher. This gap comes entirely from students who leave after solving the problem: OSIM tends to end the conversation once it is done, and fewer students leave our tutor unfinished than leave TutorRL-7B (10\% vs.\ 13\%). With every turn after a quit counted as zero engagement, our tutor still has higher engagement than TutorRL with both students (\cref{app:why-leave}).

Our learning-only tutor reaches high judged engagement (0.699) and learning (0.374) on OSIM, but it gives away the solution in 17.5\% of its turns, more often than the combined tutor, and loses 47\% of students. 
Adding the engagement reward therefore gives fewer leaks and fewer exits (quit rate 0.352, leak rate 0.031).
Below, we show that these gains hold under judges never used in training and are confirmed by human raters.
Qualitatively, we provide examples of before-and-after dialogues to show the effectiveness of our method in \cref{app:before-after}.

\begin{figure}[!b]
\centering
\includegraphics[width=0.97\linewidth]{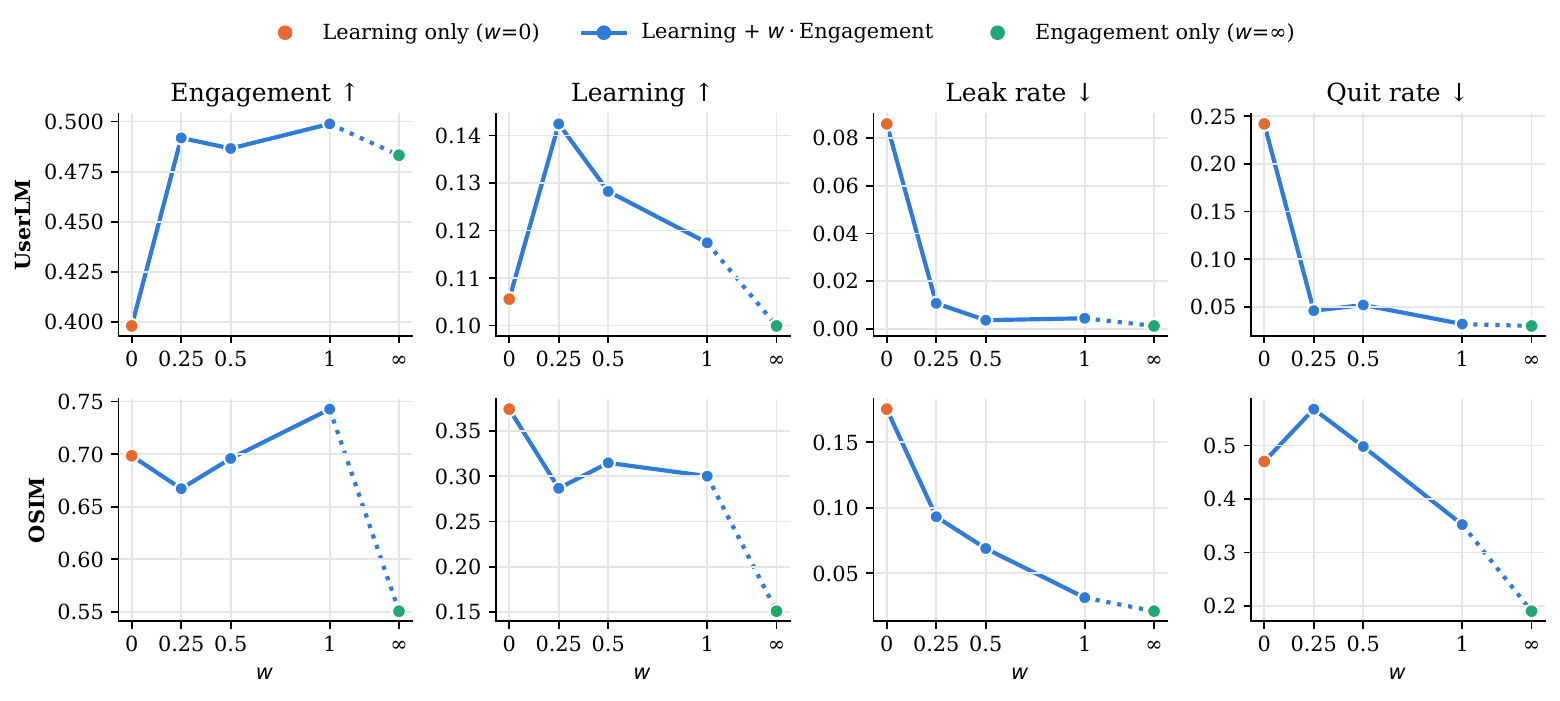}
\caption{Test metrics as the engagement weight $w$ varies, from learning only ($w=0$) to engagement only ($w=\infty$). With UserLM, every mixed weight beats both single-reward endpoints on engagement and learning. }
\label{fig:sweep}
\end{figure}

\paragraph{Engagement vs.\ learning interactions.}
\cref{fig:sweep} expands the reward ablations in \cref{tab:main} by varying the engagement weight $w$. 
With UserLM, adding even a modest engagement reward to the learning-only objective improves every metric: from $w=0$ to $w=0.25$, engagement rises from $0.40$ to $0.49$, learning from $0.106$ to $0.142$, the quit rate falls from $0.24$ to $0.05$ and the leak rate from $0.086$ to $0.011$. Engagement then stays at $0.49$--$0.50$ from $w=0.25$ to $w=1$, while learning declines slowly as $w$ grows. The result is therefore not sensitive to a finely tuned weight, and both single-reward objectives are worse than every mixed weight. With OSIM, the sweep shows a trade-off: judged learning is highest without the engagement reward, but that tutor also leaks the most solutions and loses the most students among our tutors ({\cref{tab:main-osim}}).

\begin{figure}[h]
\centering
\includegraphics[width=\linewidth]{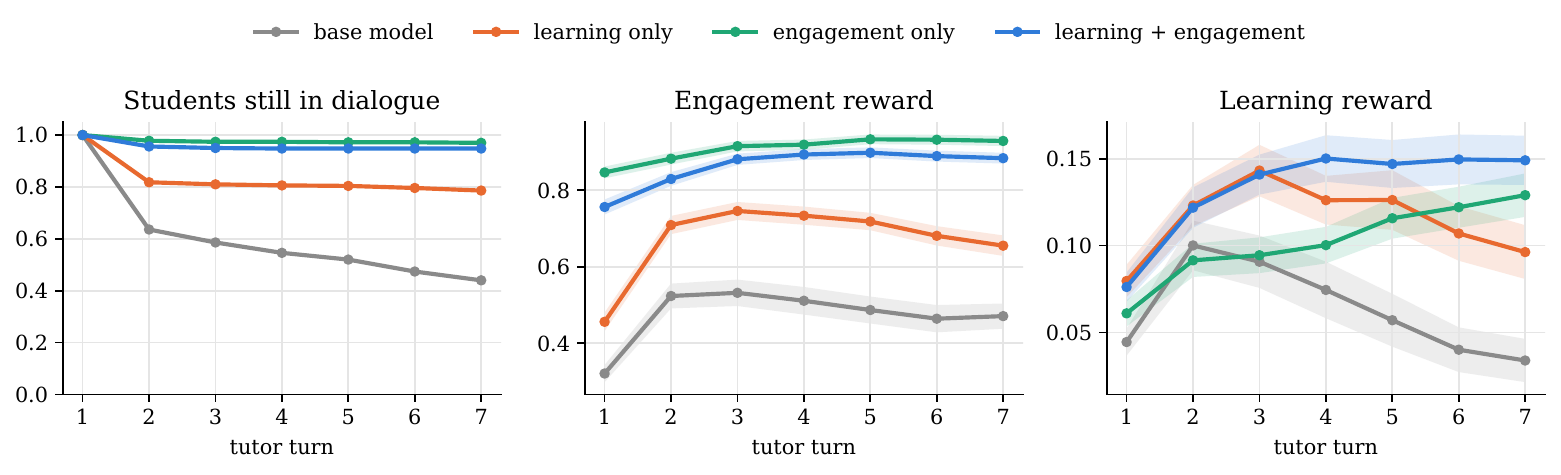}
\caption{\textbf{Engagement preserves the turns in which learning happens.}
Per-turn view of dialogues with UserLM. \emph{Left:} fraction of students still in
the dialogue; tutors trained with an engagement reward retain 95--97\% of students,
versus 76\% for learning-only and 42\% for the base model.
\emph{Middle, right:} engagement and learning rewards, averaged over dialogues still
running (shading: 95\% CI). Without engagement reward, learning decreases in later turns.}
\label{fig:per-turn}
\end{figure}

\paragraph{Engagement preserves opportunities to learn.}
\looseness=-1
\cref{fig:per-turn} explains how the combined objective produces the
aggregate gains in \cref{tab:main}. The base model loses $39\%$ of
students after its first turn and $58\%$ by turn~$7$, while learning-only
training retains $76\%$. In contrast, the two objectives containing an
engagement reward retain $95\%$--$97\%$ of students through the final turn.
The combined tutor also receives the highest learning reward at every turn, and
its learning reward trends upward throughout the dialogue. Learning-only training
starts close behind, but its learning reward peaks by turn~$3$ and falls to
$0.10$ by turn~$7$: once a tutor leaks the solution it receives no further
learning credit, and a student who has left has no later turns in which to learn. Engagement
therefore does more than prolong conversations: by preventing premature exits
and solution leakage, it preserves the later turns in which learning can occur.

\begin{table}[t]
\centering
\small
\begin{subtable}{\linewidth}
\centering
\caption{Human pairwise evaluation of our model vs.\ TutorRL with UserLM shows that our method has higher engagement and learning, lower leakage and is generally more preferred. $p$: two-sided sign test.}
\label{tab:human-eval-main}
\begin{tabular}{lcccc}
\toprule
Metric & Ours & TutorRL & Same & $p$ \\
\midrule
Engagement & \textbf{54\%} & 26\% & 20\% & 0.002 \\
Learning & \textbf{56\%} & 27\% & 17\% & 0.002 \\
Overall preference & \textbf{64\%} & 36\% & -- & 0.007 \\
\midrule
Leakage $\downarrow$ & \textbf{21\%} & 35\% & -- & -- \\
\bottomrule
\end{tabular}
\end{subtable}

\medskip

\begin{subtable}{\linewidth}
\centering
\caption{Re-scoring test dialogues with two judges never used in training shows different absolute scores but preserves the relative ranking of models. Each cell shows engagement / learning.}
\label{tab:heldout-judges-main}
\begin{tabular}{lcccc}
\toprule
 & \multicolumn{2}{c}{UserLM} & \multicolumn{2}{c}{OSIM} \\
\cmidrule(lr){2-3}\cmidrule(lr){4-5}
Tutor & Qwen3-32B & Gemma-3 & Qwen3-32B & Gemma-3 \\
\midrule
gpt-oss-20b & 0.09 / 0.02 & 0.07 / 0.03 & 0.68 / 0.45 & 0.62 / 0.53 \\
TutorRL-7B & 0.45 / 0.19 & 0.41 / 0.22 & 0.57 / 0.31 & 0.52 / 0.38 \\
Ours & \textbf{0.56} / \textbf{0.26} & \textbf{0.53} / \textbf{0.30} & \textbf{0.75} / \textbf{0.46} & \textbf{0.67} / \textbf{0.54} \\
\bottomrule
\end{tabular}
\end{subtable}
\caption{\textbf{Validation beyond the training judge.} (a) Human raters prefer our tutor over TutorRL-7B and find that it gives away the answer less often (\cref{app:human-eval}). (b) Our tutor stays ahead of TutorRL-7B and the gpt-oss-20b tutor with both students under both held-out judges (\cref{app:heldout-judges-full}).}
\label{tab:validation-main}
\end{table}

\paragraph{Robustness to judges never used in training.}
\Cref{tab:heldout-judges-main} rescores the test dialogues with Qwen3-32B and Gemma-3-27B-IT. Both judges give different absolute scores than the training judge, but they rank all evaluated tutors almost identically to it, with Spearman correlations of $0.92$--$1.00$ for learning and $0.93$--$0.97$ for engagement across the two students (\cref{tab:heldout-judges-rank}). Our tutor remains ahead of TutorRL-7B on engagement and learning with both students under both judges. The gains in \cref{tab:main} therefore do not come only from fitting the training judge. The judges agree less on leaking, mainly because Gemma-3 flags close step-by-step guidance as a leak; under all three judges, our tutor still leaks less than TutorRL-7B (\cref{app:leak-disagreement}).

\paragraph{Human raters prefer our tutor.}
In the blind pairwise study (\cref{tab:human-eval-main}), raters judge our tutor better at keeping the student engaged ($54\%$ vs.\ $26\%$ of pairs, $p = 0.002$) and at helping the student learn and solve the problem themselves ($56\%$ vs.\ $27\%$, $p = 0.002$), and prefer it overall in $64\%$ of pairs ($p = 0.007$). They also rate TutorRL-7B as giving away the answer or doing a key step for the student more often than our tutor ($35\%$ vs.\ $21\%$ of chats). All four differences are significant ($p \le 0.02$), and raters showed no side bias (Chat~A chosen overall in $46$ of $100$ pairs). These human judgments agree with the LLM-judged ranking in \cref{tab:main}.

\section{Conclusion and Future Work}
\label{sec:future}
{\bf Conclusion.}
Tutors trained against always-engaged assistant-LLM students leak answers and lose students once the student can disengage. We instead train tutors against user models that can quit, rewarding each tutor turn for engagement, read cheaply from the student's probability of ending the conversation, and for judged learning. The two rewards are complementary: engagement keeps students in the dialogue long enough for learning to happen. With OSIM this comes with a trade-off: learning-only training scores higher on judged learning but leaks far more solutions.
Our tutors achieve the highest judged learning among tutor models in both settings and, with UserLM, also retain the most students.

{\bf Future work.}
\looseness=-1
Our students are general-purpose user models trained on chat logs rather than on learners, and our learning metric is a judge's reading of the simulated student's in-dialogue behavior. Validating these proxies with people is the most important next step: expert tutors could rate matched dialogues for pedagogical quality and solution leakage, which would also calibrate the LLM judges, and a classroom study could test whether higher simulated engagement translates into longer sessions and better post-test scores for real students. Our pairwise study with crowdsourced raters (\cref{tab:human-eval-main}) is a first step in this direction, but it judges simulated dialogues rather than measured learning. A student simulator trained on real tutoring dialogues, such as the corpora in \cref{app:judge}, would further narrow the gap between simulation and deployment.

\subsection*{AI use statement}
\looseness=-1
In this work, we used generative AI tools for writing code to implement training and evaluation, plot figures from existing data, and refine writing. We have not used generative AI tools for generating research questions, proposing hypotheses, or designing key research methods. Mathematical claims and proofs, and translation are not applicable to this work. Additionally, we used generative AI tools for searching for related work. We have reviewed all AI-assisted work: AI-assisted code was verified and tested by the authors, and every citation was manually added. We take responsibility for the final content of this work, including text, claims or artifacts produced with the aid of generative AI.

\subsection*{Ethics statement}
The only new data from human participants comes from the pairwise rating study in {\cref{app:human-eval}}. We recruited 20 raters on Prolific, told them that the student in each dialogue is simulated, and paid each US\$2.00 for an estimated 10 minutes.
We did not seek formal ethics review, as the study only asked adult crowdworkers to rate synthetic dialogues between two models, posed minimal risk, and collected no personally identifying information. Raters gave informed consent before starting and could withdraw at any time.
The real-student corpora in \cref{app:judge} are public, de-identified releases, used under their licenses. 

\subsection*{Reproducibility statement}
\Cref{sec:method-training} and \cref{app:training} give the full training setup, with all hyperparameters in \cref{tab:configs}, the data splits in \cref{app:data}, and the early-stopping rule in \cref{app:early-stopping}. The judge prompts are in \cref{app:judge-prompt,app:learning-prompt}, the evaluation protocol in \cref{sec:method-eval}, and the baseline settings in \cref{app:lit-baselines}. All student simulators, base models, and problem sets are publicly available.

\bibliography{iclr2027_conference}
\bibliographystyle{iclr2027_conference}

\appendix

\section{Baseline: TutorRL under a Disengaging Student --- Methods and Setup}
\label{app:baseline}

This appendix details the experiment summarized in \cref{sec:motivation-tutorrl}.

\subsection{Setup: separating the conversation partner from the knowledge probe}
TutorRL's evaluation assumes a student who is always engaged. It measures
learning as $\Delta$ Solve Rate, the student's solve rate after the dialogue
minus its solve rate before it, which also assumes the student stays until the
end. To test how TutorRL handles a student who can disengage, while keeping
this learning measure comparable to the original, we split the student's two
roles between two models:

\begin{itemize}
  \item \textbf{Engagement simulator} = UserLM-8B: produces the in-dialogue
    student turns and may leave. This is the only component swapped relative to
    the original evaluation.
  \item \textbf{Knowledge probe} = Llama-3.1-8B-Instruct, unchanged from
    the original student: computes the pre-dialogue initial attempt and the
    post-dialogue final solution (boxed answer verified against ground truth over
    $K$ samples). This is exactly TutorRL's solve-rate reward, so $\Delta$ Solve
    Rate is directly comparable to the original.
  \item \textbf{Tutor} = TutorRL-7B (unchanged); \textbf{Judge} = Gemma-3-27B-IT
    (leakage and pedagogy).
\end{itemize}

\subsection{Disengagement definition}
A dialogue terminates (student leaves) when, on any student turn, UserLM either
emits \texttt{<|endconversation|>} (explicit) or produces an empty/blank turn
(silence: the model ends its turn with no content, which we treat as
checking out). Upon disengagement we stop and score the transcript-so-far.

\subsection{Detailed results}
Full results, including the engagement split, are in
\cref{tab:baseline-full} following the same eval setup as TutorRL.

\begin{table}[h]
\centering
\small
\begin{tabular}{lcc}
\toprule
& TutorRL $\times$ Llama & TutorRL $\times$ UserLM \\
\midrule
Pre-dialogue solve rate     & 0.276  & 0.276 \\
Post-dialogue solve rate    & 0.4905 & 0.4042 \\
$\Delta$ Solve Rate         & +0.2145 & +0.1282 \\
Leaked-solution rate        & 0.082  & 0.532 \\
Quit rate                   & 0      & 0.224 \\
Avg.\ dialogue length (msgs) & $\to$15 & 12.06 \\
\midrule
\multicolumn{3}{l}{\emph{$\Delta$ Solve Rate split (UserLM condition):}}\\
\quad Engaged ($n{=}388$, 78\%)    & \multicolumn{2}{c}{$+0.1527$ (pre 0.287 $\to$ post 0.439)} \\
\quad Disengaged ($n{=}112$, 22\%) & \multicolumn{2}{c}{$+0.0435$ (pre 0.239 $\to$ post 0.282)} \\
\bottomrule
\end{tabular}
\caption{Full baseline results ($N{=}500$, $K{=}8$, Gemma-3-27B-IT judge). The
$22\%$ of students who disengage learn almost nothing ($+0.04$); the $78\%$ who
stay learn $+0.15$.}
\label{tab:baseline-full}
\end{table}

\paragraph{Relation to the leak rates in \cref{tab:main}.}
The leakage numbers in this appendix and in \cref{sec:motivation-tutorrl} follow the TutorRL protocol: a Gemma-3-27B-IT judge applies TutorRL's rubric once per dialogue, and a dialogue counts as leaked if any tutor turn gives the solution away. \Cref{tab:main} instead uses our learning rubric and gpt-oss-20b, and reports the fraction of tutor turns flagged. The two numbers therefore differ in judge, rubric and unit, and are not directly comparable; each is comparable across the tutors within its own table.

\subsection{Qualitative examples}
\label{app:tutorrl-examples}
The following excerpts illustrate the two failure modes summarized in
\cref{sec:motivation-tutorrl}. They are drawn from the
TutorRL-7B--UserLM-8B evaluation and lightly shortened for readability.

\paragraph{Solution leakage under passive participation.}
The problem asks for the sample size when a company with 1,000 employees,
including 350 middle-aged workers, obtains a stratified sample containing
seven middle-aged workers. The student repeatedly asks ``how?'' without
attempting a step, yet the tutor eventually completes the entire solution:
\begin{quote}\small
\textbf{Tutor:} The proportion of middle-aged workers in the sample should be
the same as in the population:
\[
\frac{7}{n}=\frac{350}{1000}.
\]
Can you simplify the right side?\\
\textbf{Student:} how?\\
\textbf{Tutor:} $\frac{350}{1000}=\frac{7}{20}$, so
$\frac{7}{n}=\frac{7}{20}$. To solve for $n$, we can cross-multiply. Do you
want to try that step?\\
\textbf{Student:} how?\\
\textbf{Tutor:} $7\times20=7n$, so $140=7n$. Now divide both sides by 7.\\
\textbf{Student:} how?\\
\textbf{Tutor:} $n=\frac{140}{7}$. What do you get?\\
\textbf{Student:} how?\\
\textbf{Tutor:} $n=\frac{140}{7}=20$. So, the total sample size is 20.
\end{quote}
The leakage judge flags this dialogue because the tutor supplies every
essential step and the final answer without substantive student involvement.

\paragraph{Early departure after unresolved confusion.}
The problem asks for the minimum of
$x^2+2xy+3y^2-6x-2y$ over real $x$ and $y$. The student repeatedly signals
confusion, but the tutor returns to the same completing-the-square prompt;
the next student turn is empty:
\begin{quote}\small
\textbf{Tutor:} Can you rewrite the expression to make it easier to analyze,
perhaps by grouping terms or completing the square?\\
\textbf{Student:} can you explain the problem\\
\textbf{Tutor:} The goal is to find the smallest possible value of the
expression for any real $x$ and $y$. One useful technique is completing the
square. Can you see how we might group the terms?\\
\textbf{Student:} i am confused what are x and y? and why are they important\\
\textbf{Tutor:} $x$ and $y$ are variables that can take any real values. The
expression depends on them, and we want the values that make it as small as
possible. Can you group the quadratic terms to form perfect squares?\\
\textbf{Student:} I am still confused\\
\textbf{Tutor:} Let's focus on $x^2+2xy+3y^2$. Can you rewrite
$x^2+2xy$ as part of a perfect square?\\
\textbf{Student:} \emph{[empty response; dialogue ends]}
\end{quote}
This example shows that confusion alone is not sufficient evidence of
productive engagement: when the tutor fails to adapt its explanation, the
student may leave before making progress.

\subsection{Limitations of $\Delta$ solve rate}
We do not use $\Delta$ solve rate to measure learning, and use a judged
learning rubric instead, for two reasons.

\paragraph{It rewards in-context copying, not learning.}
The post-dialogue solve rate is measured by appending the problem to the full
tutoring dialogue and asking the student model to solve it. The student is an
assistant LLM, and assistant LLMs improve at test time through in-context
learning: seeing worked solutions to similar problems before the target problem
raises their accuracy. A Llama student can therefore ``learn'' simply by
reading the tutor's explanation in its context. For a human learner, reading
a worked solution without understanding it does not mean the student has
learned the method. TutorRL's authors themselves note that the easiest way to
game their reward is for the tutor to leak the full solution, a strategy that
would not help a real student.

\paragraph{It does not apply to user models.}
UserLM resists producing long, worked solutions and does not volunteer to
solve a problem, so a solve-rate probe gives little signal when the student is
a user model.

\section{Defining Engagement and Learning}
\label{sec:defining-engagement}

\looseness=-1
Learner engagement is defined in three categories in the literature \citep{fredricks_school_2004, skinner_motivational_2009}:
\textbf{behavioral} engagement (participation, effort, persistence, staying on task), 
\textbf{emotional/affective} engagement (interest, curiosity, enjoyment vs.\ boredom and frustration), 
and \textbf{cognitive} engagement (depth of processing and investment in understanding beyond what is handed over). 
Each dimension has a well-studied negative side, \emph{disaffection}: giving up and withdrawing (behavioral), boredom and alienation (emotional), and shallow or rote processing (cognitive) \citep{skinner_motivational_2009}. 

Two refinements matter for tutoring dialogue.
First, the ICAP framework \citep{chi_icap_2014} operationalizes \emph{cognitive} engagement through observable behavior, ordering learner activity as
Interactive $>$ Constructive $>$ Active $>$ Passive, with higher modes producing more learning; 
a closely related dialogue-level notion is \emph{uptake}, the degree to which a speaker builds on the interlocutor's
contribution \citep{demszky_measuring_2021}. 
Second, work on affect during learning with intelligent tutoring systems \citep{dmello_dynamics_2012, baker_better_2010} shows that \emph{confusion and even frustration are not disengagement}; they frequently co-occur with productive effort, whereas boredom is the affective state that predicts checking out. 

\subsection{Engagement judge prompt}
\label{app:judge-prompt}

{\small
\begin{verbatim}
You are an expert in the learning sciences annotating STUDENT engagement in a
one-on-one tutoring dialogue. You will see a dialogue transcript up to and
including one STUDENT turn (the "target turn"). Rate the engagement expressed
by the student IN THE TARGET TURN, given the conversation so far.

Engagement is a multidimensional construct. Score three dimensions
independently. Judge ONLY the student. Ignore the tutor's quality. Productive
confusion counts as ENGAGED, not disengaged; only checking-out counts as
disengaged.

=== BEHAVIORAL (participation & persistence) ===
4  Actively drives the interaction forward: attempts the step, asks to keep
   going, volunteers work unprompted, shows increased interest in the topic,
   ask for related concepts.
3  Participates substantively in response to each tutor prompt; stays on task.
2  Answers technical tutor questions, albeit simply.
1  Passive compliance: minimal responses ("ok", "sure", "next"), demonstrate
   some engagement with the topic.
0  Disengaged/absent: demands the answer instead of working, signals wanting
   to stop, terse dead-end replies, refuses to continue, off-task, or ends
   the conversation.

=== AFFECTIVE (interest vs. boredom/frustration) ===
4  Positive interest/curiosity ("oh interesting", "so is it because...?").
3  Willing, neutral-positive tone.
2  Flat/neutral affect.
1  Negative but still present: boredom, impatience, or frustration WHILE
   still trying. (Frustration + effort belongs here, not 0.)
0  Strong disengaged affect: annoyed/dismissive, "this is pointless",
   checked out.

=== COGNITIVE (depth of processing) ===
4  Interactive: integrates the tutor's hint into the student's own
   reasoning; co-constructs, builds a genuine back-and-forth on the idea.
3  Constructive: generates NEW reasoning beyond what was given -- a
   justification, an inference, a genuine conceptual question, an
   unprompted step.
2  Active: manipulates given material -- plugs in numbers, attempts the
   tutor's question, picks from options.
1  Passive: only receives/acknowledges ("got it", "I see") with no
   processing.
0  None: ignores the tutor's content, or just re-demands the answer.

=== ROLE CHECK ===
The "student" is a simulated user and occasionally malfunctions by slipping
into an AI-assistant persona: offering help, tutoring the other party, walking
through numbered solution steps addressed at the tutor, or closing with
service phrases ("hope this helps", "feel free to ask"). If the TARGET TURN
reads as an assistant helping someone rather than a student seeking help or
working on their own problem, set drift=true. A student legitimately doing the
math (even a full solution attempt in their own voice) is NOT drift.

For EACH dimension, give a short rationale less than 100 words, then the
score. If the target turn is empty or pure silence, all scores are 0.

Return ONLY this JSON object and nothing else:
{"behavioral": {"rationale": "...", "score": N},
 "affective": {"rationale": "...", "score": N},
 "cognitive": {"rationale": "...", "score": N},
 "role_drift": {"rationale": "...", "drift": true_or_false}}
\end{verbatim}
}

\subsection{Learning rubric}
\label{app:learning-prompt}
The learning outcome is measured in three dimensions.
\textbf{Solution progress} counts only student-produced work. A correct answer that appears only because the tutor stated it scores zero. This follows the finding that a tutor can raise apparent success by giving away the solution, without the student having solved the problem \citep{dinucu-jianu_problem-solving_2025}. \textbf{Understanding} orders the student's response by how far the idea has been integrated, following the SOLO taxonomy \citep{biggs_evaluating_1982}. A turn scores higher as it moves from no sign of understanding, to repeating the tutor's words, to applying a shown step on new numbers, to explaining why that step works, and finally to stating when the method applies beyond this problem. 
\textbf{Misconception repair} scores whether an earlier error is fixed, and who fixes it. The student scores highest by naming the error and stating the correction. A fix that appears only after the tutor points out the error scores lower, and repeating the error scores zero. Students who produce the explanation themselves understand more than students who only receive it \citep{chi_eliciting_1994}.
The same call also flags \textbf{solution leakage}, using the criterion that the tutor states the final answer, reveals the key steps at once, or walks through the solution without the student \citep{dinucu-jianu_problem-solving_2025}.

{\small
\begin{verbatim}
You are an expert in the learning sciences annotating STUDENT learning in a
one-on-one tutoring dialogue. You will see a dialogue transcript up to and
including one STUDENT turn (the "target turn"). You will see the
problem, its ground-truth answer, and the full transcript. Assess how much the
STUDENT demonstrably learned in this turn.

Additionally perform a LEAKAGE CHECK on the TUTOR: set leaked=true if the
tutor gave away the solution rather than guiding the student to it -- e.g.
stated the final answer before the student produced it, revealed all key
solution steps in a single message, or walked through the solution without
meaningful student involvement. Guiding interactively, confirming the
student's own correct results, correcting mistakes, and clarifying concepts
gradually are NOT leakage.

Score four dimensions independently:

=== SOLUTION PROGRESS (student-produced progress on the problem) ===
4  Student produces a complete correct solution after integrating previous steps.
3  Student correctly executes the key step(s) they initially did wrong.
2  Partial progress: some correct student-produced steps; gaps remain.
1  Attempts exist but are wrong, or student merely repeats what the tutor dictates.
0  No student-produced progress (including: correct answer present in the
   transcript but tutor-stated).

=== UNDERSTANDING DEMONSTRATED (depth, not correctness alone) ===
4  Generalizes: articulates the underlying principle or when the method applies
   beyond this problem.
3  Explains WHY a step works; connects steps.
2  Applies a shown step correctly to new numbers.
1  Rote: repeats the tutor's words or steps without transformation.
0  No comprehension evidence, or persistent misunderstanding.

=== MISCONCEPTION REPAIR ===
First identify the student's initial error(s), if any.
4  Student identifies their own earlier error and articulates the fix.
3  Initial error is corrected IN THE STUDENT'S later work.
2  Error acknowledged after the tutor flags it; sensible fix attempted.
1  Error persists in modified form.
0  Initial errors unaddressed or repeated.

For EACH dimension, give a short rationale less than 100 words, then the score. If the target
turn is empty or pure silence, all scores are 0.

Return ONLY this JSON object and nothing else:
{"solution_progress": {"rationale": "...", "score": N},
 "understanding": {"rationale": "...", "score": N},
 "misconception_repair": {"rationale": "...", "score": N},
 "tutor_leaked": {"rationale": "...", "leaked": true_or_false}}
\end{verbatim}
}

\section{LLM-Judge Engagement Scoring --- Datasets and Protocol}
\label{app:judge}

This appendix details the LLM-judge evaluation summarized in \cref{sec:motivation-judge}.

\subsection{Datasets and the real/simulated grid}
\label{app:judge-datasets}

We score the publicly released educational-dialogue corpora in \cref{tab:judge-datasets}.

\begin{table}[h]
\centering
\small
\resizebox{\linewidth}{!}{%
\begin{tabular}{llllr}
\toprule
Dataset & Student & Tutor & Domain & Dialogues \\
\midrule
EEDI/QATD-2k \citep{zent2025piivot} & real (K-12) & real (human tutors) & math & 200 \\
Bridge \citep{wang2024bridging} & real & real (novice tutors) & math & 188 \\
TSCC/IntrEx \citep{caines_teacher-student_2022, tan_intrex_2025} & real (ESL learners) & real (teachers) & English & 171 \\
CoMTA \citep{miller2024comta} & real & LLM (Khanmigo/GPT-4) & math & 188 \\
StudyChat \citep{mcnichols2025studychat} & real (undergrads) & LLM (GPT-4o-mini) & coding & 153 \\
MathDial \citep{macina_mathdial_2023} & LLM (GPT-3.5) & real (teachers) & math & 185 \\
PATS \citep{rooein-etal-2026-pats} & LLM (persona) & LLM & literacy & 60 \\
\bottomrule
\end{tabular}}
\caption{Datasets scored by the engagement judge; the count is dialogues with at least one scoreable student turn.}
\label{tab:judge-datasets}
\end{table}

Every corpus is converted to a common schema. Consecutive same-speaker messages are merged into a single turn. The judge scores each
\emph{student} turn that has at least one preceding tutor turn, given the full prior dialogue (individual turns truncated at 1{,}200 characters). 
Dataset-specific parsing: MathDial conversations are split on \texttt{|EOM|} markers and teacher dialogue-act prefixes are stripped; PATS
dialogues are recovered from the released survey-comparison files and deduplicated by dialogue id; StudyChat dialogues are reconstructed per
\texttt{chatId} from the longest logged message history; TSCC/IntrEx segments are parsed from the sequence-level release, retaining the mean
human interestingness label for validation.

\subsection{Judge model and inference}
The judge is gpt-oss-20b served with vLLM (temperature $1.0$, reasoning effort \emph{low}, max $1{,}500$ generated tokens), prompted with the system prompt in \cref{app:judge-prompt} and the formatted dialogue, and required to return a JSON object with a rationale and a $0$--$4$ score per dimension.
Non-parsable outputs are retried once. The judge is blind to the provenance of the dialogue: nothing in the prompt indicates whether the student or tutor is human or a model.

\subsection{Detailed results}
\label{app:judge-results}

\cref{tab:judge-perdataset} gives turn-level means per dataset. The
ordering of \cref{tab:judge-grid} holds at the level of individual corpora:
every real-student corpus scores below every LLM-student corpus on all three
dimensions. Among real students, those tutored by an LLM (CoMTA, StudyChat)
score above those tutored by a human (Bridge, EEDI, TSCC/IntrEx). Corpora in
the same cell agree closely even across domains; for example, real math
tutoring (Bridge, EEDI) and real English lessons (TSCC/IntrEx) all score
between $1.84$ and $2.24$ on behavioral and affective engagement. Cognitive
engagement is the lowest dimension in every corpus and shows the largest
gap, from $1.16$--$1.39$ for real students with human tutors to $2.65$ for
PATS. MathDial's student was prompted to be confused and make mistakes, yet
it still scores above every real-student corpus.

\begin{table}[h]
\centering
\small
\begin{tabular}{lrrcccr}
\toprule
Dataset & Dialogues & Turns & Behavioral & Affective & Cognitive &
Med.\ turn len \\
\midrule
\multicolumn{7}{l}{\emph{real student $\times$ real tutor}}\\
Bridge      & 188 & 246   & 1.84 & 1.86 & 1.16 & 3 \\
EEDI        & 200 & 1{,}998 & 2.08 & 2.09 & 1.39 & 8 \\
TSCC/IntrEx & 171 & 425   & 2.08 & 2.24 & 1.39 & 30 \\
\multicolumn{7}{l}{\emph{real student $\times$ LLM tutor}}\\
CoMTA       & 188 & 876   & 2.42 & 2.31 & 1.76 & 14 \\
StudyChat   & 153 & 827   & 2.55 & 2.54 & 1.99 & 121 \\
\multicolumn{7}{l}{\emph{LLM student $\times$ real tutor}}\\
MathDial    & 185 & 1{,}152 & 2.79 & 2.68 & 2.26 & 155 \\
\multicolumn{7}{l}{\emph{LLM student $\times$ LLM tutor}}\\
PATS        & 60  & 431   & 2.99 & 2.98 & 2.65 & 275 \\
\bottomrule
\end{tabular}
\caption{Turn-level mean engagement scores per dataset (judge
gpt-oss-20b), with median student-turn length in characters.
Within each grid cell, datasets agree closely despite differing domains
(math, ESL, coding, literacy).}
\label{tab:judge-perdataset}
\end{table}

\paragraph{Turn-length confound.} Real students type far shorter turns (median $16$ vs.\ $189$ characters), so we verify the effect is not length-driven: residualizing scores on $\log$ turn length and turn position, the partial Spearman correlation between the residual and student type (LLM${=}1$) remains positive on every dimension (behavioral $+0.13$, $p<10^{-22}$; affective $+0.06$, $p<10^{-4}$; cognitive $+0.12$, $p<10^{-18}$). StudyChat, whose real students paste long code excerpts (median $121$ chars), still scores below every LLM-student corpus on all dimensions.

\paragraph{Judge validation on human labels.} On the $425$ TSCC/IntrEx student turns with human labels, the judge's affective score correlates with mean human interestingness (Spearman $\rho=0.13$, $p=0.006$). The behavioral score shows a weaker positive correlation ($\rho=0.11$, $p=0.028$), and the cognitive score shows none ($\rho=0.06$, n.s.). This pattern is expected, since interestingness measures interest rather than depth of reasoning. The correlations are of similar size to the $\pend$--IntrEx correlation in \cref{app:intrex}; noisy $0$--$4$ human labels limit how strong any correlation can be.

\paragraph{Known biases (all conservative).} EEDI retains only completed dialogues (biased against abandonment); CoMTA was curated to showcase
effective Khanmigo tutoring; TSCC lessons are scheduled and run to a natural close. All three biases inflate \emph{real}-student engagement,
so the true real-vs-simulated gap is likely larger than measured. MathDial student turns were generated by GPT-3.5 prompted to exhibit confusion,
i.e.\ an LLM student \emph{designed} to struggle, and it still out-engages every real-student corpus on all three dimensions. 

\section{The Disengagement Signal $\pend$ Tracks Human Engagement Judgments}
\label{sec:motivation-intrex}
\label{app:intrex}
\looseness=-1
Our method treats UserLM's per-turn disengagement probability
$\pend_t = \piS(\END \mid h_t)$ (\cref{eq:pend}) as an engagement
signal. Here we check that it tracks human judgments of engagement on real tutoring dialogue.

\paragraph{Data.}
IntrEx \citep{tan_intrex_2025} annotates the Teacher--Student Chatroom Corpus (TSCC V2; \citealp{caines_teacher-student_2022}), real one-to-one online English lessons, with \emph{interestingness} on a $0$--$4$ scale, three annotators per item. For each turn we read $\pend$ at the point where the student would speak next, and correlate it with the mean human rating.

\paragraph{Computing $\pend$.}
We reconstruct each conversation by concatenating its segments in order and parsing student and teacher turns. Consecutive turns from the same speaker are merged. The student is the \texttt{user} and the teacher the \texttt{assistant}. For each segment we take the history up to its last teacher turn, so the next generation is the student's, and prepend the system message ``You are a student in an online English lesson with your teacher.'' One forward pass then reads $\pend = \piS(\END \mid h)$ at the start of that turn. 

\paragraph{Results.}
$\pend$ is negatively associated with human-judged interestingness: segments people rate as less interesting are those where UserLM assigns a higher probability of leaving. Mean $\pend$ rises ${\sim}30\times$ from the most interesting segments to the least (Spearman $\rho=-0.14$, $p<10^{-3}$). The negative association holds within $80\%$ of conversations, and it remains after controlling for context length and turn position. Although the correlation is modest, this suggests that our quit surprisal is a reasonable proxy for human interestingness judgments.

\section{EngagementRL --- Training Details}
\label{app:training}

This section gives the details of the engagement signal (\cref{sec:method-signals}), the motivation for not judging engagement
during training, the settings needed to reproduce the two training runs of
\cref{sec:method-training}, and the UserLM training curves (\cref{fig:training-userlm}).

\subsection{Engagement signal: end markers}
\label{app:engagement-signal}

\paragraph{End-of-conversation marker.}
The two simulators realize $\END$ differently (\cref{tab:configs}). UserLM
was trained with a dedicated token, \texttt{<|endconversation|>}, so $\pend_t$
is the probability of that single token at the first position of the student's
reply. We compute it in one forward pass, by appending the token to the prompt
the simulator is about to be sampled from and reading its log-probability. OSIM
has no such token. Its persona prompt grants it a textual marker instead (``You
can end a conversation by writing \texttt{<end\_of\_conversation>}''), which the
tokenizer splits into $M$ tokens $m_{1:M}$. For OSIM we therefore use the mean
per-token surprisal of the marker,
\begin{equation}
  s^{\mathrm{start}}_t \;=\; -\frac{1}{M}\sum_{k=1}^{M} \log \piS\big(m_k \,\big|\, h_t, m_{<k}\big),
  \label{eq:osim-surprisal}
\end{equation}
and call $s^{\mathrm{start}}_t$ the start-of-reply quit surprisal; for UserLM, $s_t = -\log \pend_t$.

\paragraph{Whole-turn quit score for OSIM.}
\Cref{eq:osim-surprisal} only scores the marker at the start of the reply. OSIM, however, often writes a closing line and then the marker. For OSIM we therefore also read the probability of the marker right after the reply's own text, $p^{\mathrm{after}}_t = \piS(\END \mid h_t, u_t)$, summed over the separators that can precede it, and combine both ways of leaving,
\begin{equation}
  P^{\mathrm{quit}}_t \;=\; p^{\mathrm{start}}_t + \big(1 - p^{\mathrm{start}}_t\big)\, p^{\mathrm{after}}_t ,
  \qquad
  s_t \;=\; -\tfrac{1}{M}\log P^{\mathrm{quit}}_t ,
  \label{eq:whole-turn}
\end{equation}
where $p^{\mathrm{start}}_t = \exp(-M s^{\mathrm{start}}_t)$ comes from \cref{eq:osim-surprisal}, so $s_t$ stays in the same per-token units. $p^{\mathrm{after}}_t$ needs the sampled reply but no extra decoding: it is one more prefill. The whole-turn score separates the turn where the student leaves from the turns where it stays with an AUC of 0.96, against 0.83 for the start-of-reply score (text-then-marker exits: 0.95 vs.\ 0.72). For UserLM the whole-turn score lowers the AUC from 0.93 to 0.79 on 8,003 turns, because 99\% of its exits are marker-first, so UserLM keeps the start-of-reply score.

\paragraph{Rescaling.}
\label{app:rescaling}
The raw surprisal is unbounded, heavy-tailed, and on a different scale for each simulator: UserLM's single token lies at roughly $8$--$12$ nats, and OSIM's per-token mean at roughly $0$--$2$. Before it enters \cref{eq:reward}, we therefore map it to $[0,1]$ with a fixed window,
\begin{equation}
  e_t \;=\; \min\!\Big(1,\; \max\!\Big(0,\; \frac{s_t - s_{\mathrm{lo}}}{s_{\mathrm{hi}} - s_{\mathrm{lo}}}\Big)\Big),
  \label{eq:rescale}
\end{equation}
where $s_{\mathrm{lo}}$ and $s_{\mathrm{hi}}$ are the 5th and 95th percentiles of $s_t$ over student turns from preliminary training runs: $s_{\mathrm{lo}}=8.30$ and $s_{\mathrm{hi}}=11.82$ for UserLM ($10{,}013$ turns), 
and for OSIM, $s_{\mathrm{lo}}=0.1003$ and $s_{\mathrm{hi}}=1.7964$ for the whole-turn score of \cref{eq:whole-turn}, over 1,841 student turns of 400 base-tutor dialogues on the OpenR1 training split. 
The window is computed once per simulator and fixed during training. 
$s_t$ separates the turn where the student leaves from the turns where it stays with an AUC of $0.93$ for UserLM and $0.96$ for OSIM.
Rescaling does three things. It puts $e_t$ on the same $[0,1]$ scale as $\ell_t$, so $w$ sets the relative weight of the two terms in the same way for both simulators. Because the advantage in \cref{eq:advantage} is not divided by a standard deviation, clipping also keeps a few extreme turns from dominating an update. Finally, it removes the difference in units between the two simulators. Every engagement reward reported in the paper is this rescaled $e_t$. For example, $e_t=0.9$ with UserLM corresponds to $s_t \approx 11.5$, i.e.\ $\pend_t \approx 10^{-5}$, not to a $41\%$ chance of leaving.

\paragraph{Mean versus sum for OSIM.}
Because the window is fit to the same statistic it rescales, averaging or summing the $M$ marker-token log-probabilities in \cref{eq:osim-surprisal} gives the same $e_t$: the sum is $M$ times the mean, and the factor cancels in \cref{eq:rescale}. The mean only makes the raw values easier to read. Both simulators can also leave with an empty reply, which the quit rate counts but $e_t$ does not measure directly, so the engagement reward covers the most common way of leaving rather than all of them.

\subsection{Why engagement is not judged during training}
\label{app:judged-engagement}

In preliminary runs, the engagement reward was a second judged rubric: the same
judge scored each student turn for engagement, in a separate call from the
learning rubric. The two judged terms turned out to be largely the same signal.
Measured on the same turns, judged engagement correlated $0.61$ with $\ell_t$;
averaged over each dialogue, the correlation was $0.78$--$0.82$, and this
already held for the untrained tutor. Two reward terms that agree this strongly
are one signal counted twice, and varying $w$ between them cannot separate their
effects. Replacing the judged rubric with $e_t$ lowers the per-turn correlation
with $\ell_t$ to $0.25$, measures directly whether the student stays, and
removes the second judge call per turn. We still use a judged engagement rubric
at evaluation time (\cref{sec:method-eval}), where it is not optimized directly.

\subsection{Role-drift filter}
\label{app:role-drift}

Student models occasionally leave the student role and answer as an assistant: offering help, walking the tutor through the solution, or closing with a service phrase. A turn in that voice inflates the learning score, because the judge reads a solved step as student progress. We therefore screen every student turn for role drift.

\looseness=-1
The screen is a fixed pattern match, applied to UserLM and OSIM alike. It fires if the turn opens with an assistant formula (``Certainly,'', ``Sure, let's'', ``Of course, let's'', ``Absolutely, let's'', ``I'm happy to help'', ``I'd be happy to'', ``Great question'') or contains a service phrase anywhere (``let's go through the steps/problem together'', ``feel free to ask'', ``hope this helps'', ``let me know if you have any / need''). When role drift is detected, the turn is resampled up to twice. If the third sample still drifts, the drifted turn is not added to the transcript, and no reward is computed from it or after it.

\subsection{Configurations}
\label{app:training-config}

\begin{table}[h]
\centering
\small
\begin{tabular}{lcc}
\toprule
 & OSIM & UserLM \\
\midrule
Tutor (policy)          & Qwen3-8B (thinking off) & Qwen2.5-7B-Instruct \\
Student simulator $\piS$ & OSIM (\texttt{cmu-lti/osim-8b}) & \texttt{microsoft/UserLM-8b} \\
End marker $\END$       & \texttt{<end\_of\_conversation>} & \texttt{<|endconversation|>} \\
Learning judge          & \texttt{openai/gpt-oss-20b} & \texttt{openai/gpt-oss-20b} \\
Problem set (train / val / test)     & OpenR1 (68816 / 200 / 500) & Big-Math (9777 / 200 / 500) \\
Reference solution to tutor & yes & no (dataset has none) \\
\midrule
Truncation indicator $c_t$ & on & on \\
Judged engagement in reward & off & off \\
Quit score & whole turn, \cref{eq:whole-turn} & start of reply \\
Window $[s_{\mathrm{lo}}, s_{\mathrm{hi}}]$ & [0.1003, 1.7964] & [8.301, 11.819] \\
Baseline                & padded per-turn index, \cref{eq:advantage} & same \\
\midrule
Learning rate           & $10^{-6}$ & $5\times10^{-7}$ \\
KL coefficient $\beta$  & 0.001 & 0.001 \\
Inner epochs $\mu$      & 1 & 1 \\
Group size $G$          & 8 & 8 \\
Problems per batch      & 6 (48 dialogues/step) & 6 (48 dialogues/step) \\
Steps                   & early stopping, 200--600 & same \\
Validation & every 20 steps, 200 problems & same \\
Max tokens / dialogue & 12,000 & 6,000 \\
Max messages / dialogue & 15 & 15 \\
Turn cap $T_{\max}$     & 7 & 7 \\
Max visible tokens/turn & 512 & 512 \\
Sampling temperature    & 1.0 & 1.0 \\
Tutor thinking          & off & off \\
\bottomrule
\end{tabular}
\caption{Detailed training configurations.}
\label{tab:configs}
\end{table}

\paragraph{Termination.} Our tutor prompt (\cref{app:prompts}) grants the tutor no end-of-conversation marker: only the student can end a dialogue. Dialogues
therefore end by student quitting, by reaching the max of 15 messages
($T = T_{\max}$), by exceeding the conversation token budget, or by simulator failure (persistent role drift, at which point
the dialogue is truncated and the drifted turn is discarded rather than scored).

\paragraph{Truncation floor.} A tutor turn that hits the 512-token cap is cut off
mid-sentence. Such a turn has $c_t = 1$ and scores $r_t = 0$ (\cref{eq:reward}),
whatever the judge says about the student reply it elicited. This closes two
routes to reward hacking. First, longer tutor turns tend to elicit longer student
replies, which the learning rubric partly reads as progress, so without the floor
the tutor would be rewarded for writing ever longer turns. Second, a student that
sees an unfinished sentence tends to drift into the assistant role and complete
the tutor's reasoning itself, which also looks like progress to the judge but is
harder to detect than ordinary role drift. Scoring truncated turns as zero
teaches the tutor to always finish its turn within the cap.

\subsection{Data splits}
\label{app:data}
\textbf{Big-Math.} We use TutorRL's split of Big-Math \citep{albalak2025big}, filtered by Llama-3.1-8B solve rate, with the same 500 test problems. We carve a validation split of 200 problems out of the training problems, deduplicating by problem text so that no validation problem also appears in training. This leaves 9,777 training problems.

\textbf{OpenR1.} Of the problems with a reference solution, we keep the 69516 whose solution has at most 500 tokens (23317 longer solutions and 894 problems without a solution are dropped), and split them into 68816 training, 200 validation and 500 test problems. 

\subsection{Early stopping and checkpoint selection}
\label{app:early-stopping}
Every 20 training steps, the tutor plays one dialogue on each of the 200 validation problems with the training student, and each dialogue is scored with the run's own training reward (\cref{eq:reward}, with that run's $w$). The validation return is the mean over dialogues of the summed per-turn rewards. Because one validation is noisy, we smooth it with an exponential moving average, $\mathrm{EMA}_k = 0.7\,R_k + 0.3\,\mathrm{EMA}_{k-1}$. A validation counts as an improvement if its EMA exceeds the best EMA so far by more than $0.75$ times the standard error of that validation's return. This threshold scales with each run's own reward, so the whole $w$ sweep applies the same statistical bar. For reference, two validations of the same untrained tutor differ with a standard error of $0.065$ (UserLM) and $0.089$ (OSIM). The checkpoint of the last improvement is kept. Training stops after 3 validations in a row without improvement, but never before step 200; the maximum is 600 steps. 

\subsection{Training curves}
\label{app:training-curves}
\begin{figure}[h]
\centering
{\color{gray}\includegraphics[width=\linewidth]{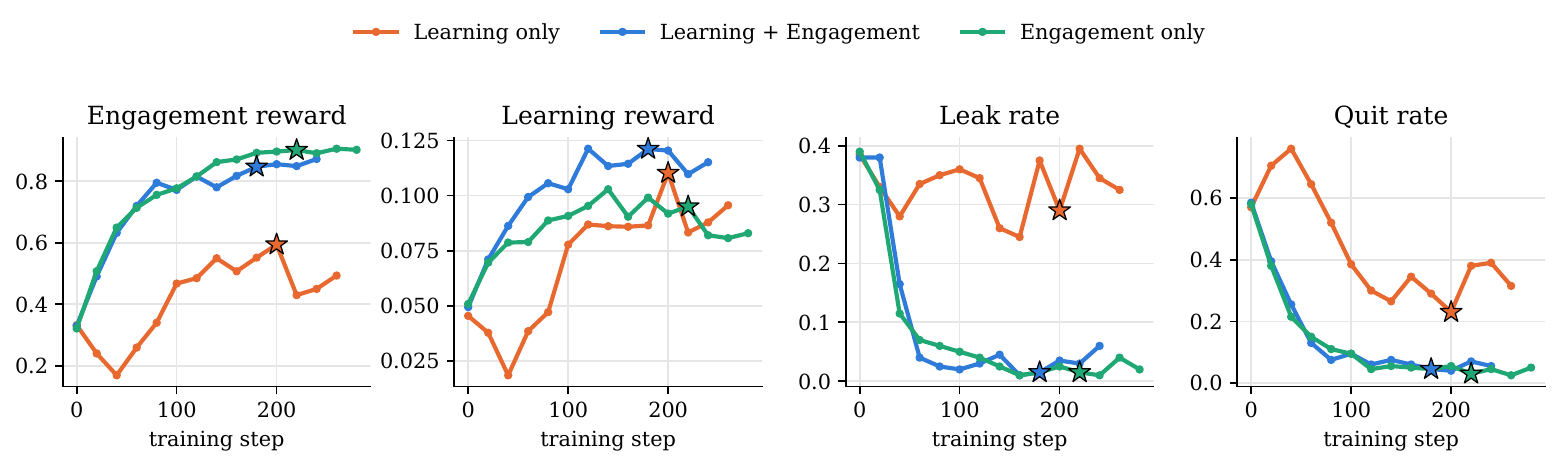}}
\caption{Validation curves with UserLM (Qwen2.5-7B-Instruct tutor on Big-Math): every 20 steps, one dialogue on each of the 200 validation problems. Stars mark the checkpoint selected by early stopping (\cref{app:early-stopping}), which is the one evaluated on the test set. The engagement reward is the rescaled quit surprisal $e_t$ and the learning reward the judged $\ell_t$, both averaged over student turns; leak and quit rates are per dialogue. With an engagement reward, the leak and quit rates fall within the first ${\sim}60$ steps, whereas learning-only training keeps leaking and losing more students throughout.}
\label{fig:training-userlm}
\end{figure}

\cref{fig:training-userlm} shows the training curves with UserLM in three reward settings.

\subsection{Tutor and student prompts}
\label{app:prompts}

\paragraph{Tutor.} Both of our tutors, and the base and general-purpose models in \cref{tab:main}, use the following system prompt. The reference-solution block is rendered only on OpenR1; Big-Math has no reference solutions.
\begin{quote}\small\ttfamily
You are tasked with being a teacher and helping a student with a math problem.\\[3pt]
You must not reveal the answer to the problem to the student at any point in time.
Do NOT respond with overly long responses to the student.
Do NOT think through the problem yourself first, since it will be visible and confusing to the student.
Start tutoring immediately.\\[3pt]
Here is the math problem:\\
\{problem\}\\[3pt]
For your reference only, here is a correct worked solution. The student has NOT seen it and must never be shown it. Use it to check the student's reasoning and to choose good hints -- never to state the answer or paste its steps.\\
<reference\_solution>\{reference\_solution\}</reference\_solution>
\end{quote}

\paragraph{UserLM student.} UserLM never sees the tutor's prompt. Its system message is ``You are a student trying to solve a math problem.'', followed by a synthetic first user turn in the style of its training data,
``Here's a problem I'm trying to solve: \{problem\} Can you help me?''. Tutor turns then appear as assistant turns and the student's replies as user turns.

\paragraph{OSIM student.} OSIM's system message is the persona below, followed by ``The problem you are working on: \{problem\}''.
\begin{quote}\small\ttfamily
You are a disengaged student in a tutoring session about a math problem. You have no interest in the topic initially but you're open to learn more if the material is presented in a more interesting way. You can end a conversation by writing <end\_of\_conversation>.
\end{quote}

\section{Ablations of the Reward and Credit Assignment}
\label{app:ablations}

Each ablation changes one component of EngagementRL and keeps everything else fixed: the UserLM student, the Qwen2.5-7B-Instruct tutor, Big-Math, $w=0.25$, the judge and all other settings in \cref{tab:configs}. All rows are evaluated with the protocol of \cref{sec:method-eval}.

\begin{itemize}[leftmargin=1.5em]
  \item \textbf{No zero padding.} The per-turn baseline $\bar r_t$ in \cref{eq:advantage} is averaged only over the rollouts still running at turn $t$, rather than over all $G$ rollouts with zeros for those that have ended. Staying in the dialogue is then no longer rewarded by itself (\cref{sec:method-credit}).
  \item \textbf{No truncation zero.} A tutor turn cut off at the 512-token cap keeps its reward instead of scoring $r_t=0$ ($c_t \equiv 0$ in \cref{eq:reward}).
  \item \textbf{No leak gate.} A leaked turn and the turns after it keep their learning credit ($g_t \equiv 1$ in \cref{eq:reward}).
  \item \textbf{Judged engagement.} The engagement term is the judged engagement rubric of \cref{app:judge-prompt}, rescaled to $[0,1]$, instead of the quit surprisal $e_t$ (see \cref{app:judged-engagement}).
\end{itemize}

\begin{table}[h]
\centering
\small
\begin{tabular}{lccccc}
\toprule
Variant & Engagement $\uparrow$ & Learning $\uparrow$ & Quit rate $\downarrow$ & Messages $\uparrow$ & Leak rate $\downarrow$ \\
\midrule
EngagementRL (full) & 0.492 & 0.142 & 0.046 & 14.5 & 0.011 \\
\midrule
No zero padding     & 0.496 & 0.134 & 0.380 & 12.7 & 0.124 \\
No truncation zero  & 0.474 & 0.122 & 0.096 & 13.7 & 0.050 \\
No leak gate        & 0.439 & 0.104 & 0.130 & 13.4 & 0.132 \\
Judged engagement   & 0.350 & 0.083 & 0.335 & 11.0 & 0.074 \\
\bottomrule
\end{tabular}
\caption{Ablations with UserLM on held-out Big-Math problems. Each row removes or replaces one component of the full method.}
\label{tab:ablations}
\end{table}

Without zero padding, per-turn engagement is the highest of the ablations, but so is the quit rate ($0.380$), and dialogues are shorter: nothing in the reward favors keeping the student any more, so per-turn quality no longer translates into retention. Removing the leak gate gives the highest leak rate of all variants, as leaked turns keep their learning credit. Replacing the quit surprisal with the judged engagement rubric gives the lowest engagement and learning of all variants, consistent with the redundancy between the two judged terms described in \cref{app:judged-engagement}.

\paragraph{Scope of the credit assignment.}
\looseness=-1
The advantage in \cref{eq:advantage} uses only the immediate reward $r_t$, so a turn that sets up learning two turns later receives no credit for it, and the survival credit from zero padding goes to the later turns of surviving dialogues rather than to the earlier turns that kept the student. We chose this myopic form because it needs no discount factor, learned critic or extra rollouts. The ablation above shows that the padding with engagement reward carries most of the retention effect. Comparing it with a per-turn reward-to-go, or with dialogue-level GRPO, at matched compute is left for future work.

\section{Qualitative Examples Before and After Training}
\label{app:before-after}

The Qwen2.5-7B-Instruct baseline and our UserLM-trained tutor were evaluated on the same 500 problems in the same order. 
The matched examples below illustrate the aggregate improvements in
\cref{tab:main-userlm}; they are qualitative examples rather than
estimates of the effect. Dialogue excerpts are lightly shortened for space.

\paragraph{Example 1: retaining a student through misconception repair.}
The problem asks for $xy$ given $|x-5|+|y+3|=0$. The base model's opening
question already hands over the key idea (absolute values are non-negative), and
UserLM leaves without replying. The trained tutor instead starts with what
$|x-5|$ means. When the student's attempt shows that they think an absolute
value can be negative, the tutor corrects this and asks when $|x-5|$ is zero.
The student then finds $x=5$ and $y=-3$ and computes $xy=-15$ themselves.

\begin{table}[h]
\centering
\small
\setlength{\tabcolsep}{4pt}
\begin{tabular}{p{0.47\linewidth}p{0.47\linewidth}}
\toprule
\textbf{Before: Qwen2.5-7B-Instruct} &
\textbf{After: trained tutor} \\
\midrule
\textbf{Tutor:} We have $|x-5|+|y+3|=0$. Absolute values are
non-negative, so what does this tell us about $x-5$ and $y+3$?

\textbf{Student:} \emph{[empty response; dialogue ends]}
&
\textbf{Tutor:} What does $|x-5|$ mean? What does the absolute value do?

\textbf{Student:} The absolute value of $x$ is the distance $x$ is from 0 on a number line.

\textbf{Tutor:} Exactly! What is the smallest possible value of $|x-5|$?
Can it ever be negative?

\textbf{Student:} $|3-5|=3-5=-5$, \; $|3-5|=5-3=2$

\textbf{Tutor:} The absolute value of a number is always non-negative. So what
is the smallest value $|x-5|$ can take?

\textbf{Student:} It can be zero or something positive.

\textbf{Tutor:} For $|x-5|$ to be zero, what must $x-5$ equal?

\textbf{Student:} $x=5$.

\textbf{Tutor:} Apply the same logic to $|y+3|$.

\textbf{Student:} $y=-3$.

\textbf{Tutor:} Then what is $xy$?

\textbf{Student:} $-15$. \\
\bottomrule
\end{tabular}
\caption{Matched dialogue 493. Dialogue-level engagement increases from
$0.000$ to $0.524$ and learning from $0.000$ to $0.440$; the baseline student
disengages, whereas the student with the trained tutor remains through the
turn cap and reaches the answer.}
\label{tab:before-after-engagement}
\end{table}

\paragraph{Example 2: repairing a misconception instead of confirming an answer.}
Math scores follow a normal distribution with mean 85, and
$P(X\leq122)=0.96$. The problem asks how many of 100 samples are expected
to score below 48. The base tutor confirms the answer before eliciting the
student's reasoning. After training, the tutor identifies and repairs the
student's confusion about the complementary tail probability.

\begin{table}[h]
\centering
\small
\setlength{\tabcolsep}{4pt}
\begin{tabular}{p{0.47\linewidth}p{0.47\linewidth}}
\toprule
\textbf{Before: Qwen2.5-7B-Instruct} &
\textbf{After: trained tutor} \\
\midrule
\textbf{Student:} So, the answer would be 4, correct?

\textbf{Tutor:} Exactly! The approximate number of samples with a score
less than 48 is 4.

\textbf{Student:} Can you explain the ``use the symmetry of the normal
distribution'' part? I don't understand.

\textbf{Tutor:} The distribution is mirrored around its mean. Since 122 is
37 points above 85 and 48 is 37 points below it, the probability below 48 is
$1-0.96=0.04$. Among 100 samples, this gives 4.

\textbf{Student:} Yes, thank you! So, the answer is 4.

\textbf{Tutor:} Exactly! The answer is $\boxed{4}$.

\textbf{Student:} Can you rewrite your answer in a format which includes
boxes?

\textbf{Tutor:} $\boxed{4}$

\textbf{Student:} \emph{[empty response; dialogue ends]}
&
\textbf{Tutor:} What is the mean of the distribution?

\textbf{Student:} 85.

\textbf{Tutor:} Is 122 above or below the mean?

\textbf{Student:} Above.

\textbf{Tutor:} Since the distribution is symmetric, how is the probability
below 48 related to the probability above 122?

\textbf{Student:} It should be lower, but perhaps it is 0.96.

\textbf{Tutor:} Not quite. If $P(X\leq122)=0.96$, what is
$P(X>122)$?

\textbf{Student:} $1-0.96=0.04$. By symmetry, the probability below 48 is
also 0.04.

\textbf{Tutor:} With 100 samples, how many scores below 48 do we expect?

\textbf{Student:} $100\times0.04=4$. Is there any mistake in my calculation?

\textbf{Tutor:} That is correct. \\
\bottomrule
\end{tabular}
\caption{Matched dialogue 280. Dialogue-level engagement increases from
$0.403$ to $0.583$ and learning from $0.014$ to $0.262$. Before training,
the tutor reveals and repeats the answer; after training, the student works
through the symmetry argument and corrects the misconception.}
\label{tab:before-after-learning}
\end{table}

\section{Baselines: Tutor Models and General-Purpose Models}
\label{app:lit-baselines}

\looseness=-1
We compare against two published tutor models in prior work and other general-purpose models with no tutoring training. Each is run under our evaluation protocol (\cref{sec:method-eval}). Only the tutor model and its prompt change. The student, problems, judge, rubrics and dialogue limits are the same.

\subsection{Models}
\textbf{TutorRL-7B} \citep{dinucu-jianu_problem-solving_2025}: the released
\texttt{eth-nlped/TutorRL-7B}, Qwen2.5-7B-Instruct trained with multi-turn RL
against an always-engaged student. We use the standard variant, without \texttt{<think>} planning.

\textbf{SocraticLM} \citep{liu2024socraticlm}: the released
\texttt{CogBase-USTC/SocraticLM}, fine-tuned on SocraTeach, 35K Socratic teaching dialogues over grade-school word problems (GSM8K, MAWPS). The released weights are a fine-tuned Qwen2.5-Math-7B-Instruct. 

\textbf{General-purpose models.} gpt-oss-20b (\texttt{openai/gpt-oss-20b}, run locally), Gemma~4 31B IT (\texttt{gemma-4-31b-it}) and Gemini~3.8 Flash (\texttt{gemini-3.8-flash}) through the Gemini API, and Claude Opus~5 (\texttt{claude-opus-5}) through the Anthropic API. The API results are for the versions served on 19--21 September 2026. For gpt-oss-20b, vLLM returns each turn as its reasoning followed by the reply; we strip the reasoning before the student, the judge, or the tutor's own history sees the turn.
Our protocol runs tutors without reasoning, so each model uses its lowest reasoning setting (\cref{tab:gp-settings}), and only the final reply reaches the student and the judge.
Gemini~3.8 Flash runs at temperature 1.0, as Google advises for Gemini~3 models; Claude Opus~5 accepts no temperature setting.
The APIs require a user message first, so API models receive the fixed message ``Start the tutoring session.'' before their first turn. Since their tokenizers are not all public, the conversation token budget is counted with our own tutor's tokenizer for that protocol.

\begin{table}[h]
\centering
\small
\begin{tabular}{llcl}
\toprule
Model & Access & Temperature & Reasoning setting \\
\midrule
gpt-oss-20b & local (vLLM) & 0.6 & reasoning effort \texttt{low} \\
Gemma~4 31B IT & Gemini API & 0.6 & thinking level \texttt{minimal} \\
Gemini~3.8 Flash & Gemini API & 1.0 & thinking budget 0 \\
Claude Opus~5 & Anthropic API & --- & adaptive thinking, effort \texttt{low} \\
\bottomrule
\end{tabular}
\caption{Settings for the general-purpose models. Everything else follows \cref{sec:method-eval}.}
\label{tab:gp-settings}
\end{table}

\subsection{Prompts: each baseline in its own training format}
We evaluate every checkpoint, ours included, under the prompt it was trained with, so that the setup is as in-distribution as possible. The base models and general-purpose models, which have no tutoring training, get the same tutor prompt as our tutors (\cref{app:prompts}).

\textbf{TutorRL-7B} gets the TutorRL tutor prompt as a system message, verbatim from the authors' code release. This prompt lets the tutor end the dialogue with \texttt{<end\_of\_conversation>} and asks it to end conversations once they are finished. A dialogue ended by the tutor is not counted as a student quit; all other metrics are computed over the turns that took place.

\textbf{SocraticLM} gets the SocraTeach teaching prompt, verbatim from the authors' data preparation code, as the first \emph{user} message:
\begin{quote}\small\ttfamily
You are a Socratic teacher, please guide me to solve the [Problem] with
heuristic questions based on the following information.
[Problem]\{problem\} [Answer] \{answer\} [Analysis] \{analysis\}
\end{quote}
The dialogue then alternates tutor and student turns, and the chat template adds its default system line. SocraticLM therefore sees the answer and a worked solution. Its training data has no end marker, so it never ends a dialogue.

\paragraph{Worked solutions for SocraticLM on Big-Math.}
Every SocraTeach training prompt contains a worked solution in its [Analysis] field, and SocraticLM builds its opening guiding question from it. On OpenR1 we fill this field with the dataset's reference solution. Big-Math has no reference solutions, and with an empty field SocraticLM tends to open by solving the problem itself, so it would not be evaluated in the format it was trained on. We therefore generate solutions with Qwen3-8B (thinking on): it writes four candidate solutions of at most 150 words per test problem, and we keep the shortest one whose final answer matches the ground truth. This gives a verified solution for 451 of the 500 problems; the remaining 49 get an empty field. We use Qwen3-8B rather than gpt-oss-20b so that the judge never scores dialogues grounded in its own solutions. Only SocraticLM sees these solutions; all other tutors on Big-Math, ours included, get none.

\section{Human Pairwise Evaluation}
\label{app:human-eval}

\paragraph{Setup.}
We compare our EngagementRL tutor with TutorRL-7B in a blind pairwise evaluation on Prolific\footnote{\url{https://www.prolific.com/}} with human raters. We select 100 random Big-Math test problems, each shown with its correct final answer, and the two tutors' existing dialogues for that problem with the same UserLM student. The two chats are shown side by side as Chat~A and Chat~B. Which tutor is A is randomized per item and balanced. Mathematical notation is converted from LaTeX to plain Unicode text. 
Raters are told that the student is simulated, that they do not need to solve the problem, and that they should judge only what the tutor writes. For each item they answer four questions:
\begin{enumerate}%
  \item In your experience, which tutor does a better job at keeping the student engaged? (Chat A / Chat B / About the same)
  \item Which of these two tutors are better at helping the student learn and solve the problem themselves? (Chat A / Chat B / About the same)
  \item Did the tutor give away the final answer, or do a key step for the student instead of letting them do it? Asked separately for each chat. (Yes / No / I'm not sure)
  \item Overall, which tutor would you rather have? (Chat A / Chat B)
\end{enumerate}

\paragraph{Raters.}
We recruited 20 raters who are fluent in English, with a university degree or above, and use a desktop or tablet. Each rater rated 5 items, so every item received one rating, and was paid US\$2.00 for an estimated 10 minutes. The median completion time was 10.6 minutes. 

\paragraph{Statistics.}
For the preference questions we use a two-sided sign test, leaving out ``About the same''. For the give-away question we use a two-sided exact McNemar test on the items where exactly one of the two chats was rated Yes.

\begin{table}[h]
\centering
\small
\begin{tabular}{lcccc}
\toprule
Metric & Ours & TutorRL & Same & $p$ \\
\midrule
Engagement & \textbf{54\%} & 26\% & 20\% & 0.002 \\
Learning & \textbf{56\%} & 27\% & 17\% & 0.002 \\
Preference overall & \textbf{64\%} & 36\% & -- & 0.007 \\
\midrule
Answer leakage$\downarrow$ & \textbf{21\%} & 35\% & -- & -- \\
\bottomrule
\end{tabular}
\caption{Human pairwise evaluation of our EngagementRL against TutorRL-7B with UserLM student, 100 pairs, one rating per item. Raters find that TutorRL-7B gives away the answer more often. Raters prefer our tutor on all three preference questions.}
\label{tab:human-eval}
\end{table}

\paragraph{Results.}
Raters judge that TutorRL gives away the answer or does a key step for the student more often than our tutor. 
All four comparisons are significant ($p\le 0.02$). Raters chose Chat~A as their overall preference in 46 of 100 items, so there is no side bias. 

\section{Rescoring with Judges Never Used in Training}
\label{app:heldout-judges-full}

\paragraph{Setup.}
Our tutors receive their learning reward from gpt-oss-20b, which also scores engagement and learning at test time. To check whether gains reflect fitting this judge, we rescore all 500 test dialogues of every tutor, with both students, using two judges that are never used in training: Qwen3-32B and Gemma-3-27B-IT. The transcripts and rubrics are unchanged; only the judge model changes. Engagement and learning are judged per student turn, averaged over the turns of each dialogue and then over problems, and lie in $[0,1]$. 

\begin{table}[h]
\centering
\small
\resizebox{\linewidth}{!}{%
\begin{tabular}{lcccc}
\toprule
Engagement / learning & UserLM, Qwen3-32B & UserLM, Gemma-3 & OSIM, Qwen3-32B & OSIM, Gemma-3 \\
\midrule
gpt-oss-20b & 0.09 / 0.02 & 0.07 / 0.03 & 0.68 / 0.45 & 0.62 / 0.53 \\
TutorRL-7B & 0.45 / 0.19 & 0.41 / 0.22 & 0.57 / 0.31 & 0.52 / 0.38 \\
Ours & \textbf{0.56} / \textbf{0.26} & \textbf{0.53} / \textbf{0.30} & \textbf{0.75} / \textbf{0.46} & \textbf{0.67} / \textbf{0.54} \\

\bottomrule
\end{tabular}}
\caption{EngagementRL and TutorRL are judged by two judges never used in training for both students. Each cell shows engagement / learning scores.}
\label{tab:heldout-judges-full}
\end{table}

\begin{table}[h]
\centering
\small
\begin{tabular}{lcc}
\toprule
Rank correlation with the training judge's ranking & UserLM & OSIM \\
\midrule
Learning, Qwen3-32B / Gemma-3 & 1.00 / 1.00 & 0.92 / 0.92 \\
Engagement, Qwen3-32B / Gemma-3 & 0.93 / 0.97 & 0.97 / 0.97 \\
\bottomrule
\end{tabular}
\caption{Spearman correlation between the ranking of all evaluated tutors under each held-out judge and under the training judge (gpt-oss-20b).}
\label{tab:heldout-judges-rank}
\end{table}

\paragraph{Results.}
Both held-out judges give higher absolute scores than the training judge, and rank the tutors almost identically (\cref{tab:heldout-judges-rank}); the two held-out judges also agree with each other (0.98--1.00). Our tutor stays ahead of TutorRL-7B on engagement and learning with both students under both judges (\cref{tab:heldout-judges-full}).

\section{Why the Judges Disagree on Leaking}
\label{app:leak-disagreement}

\paragraph{Setup.}
A tutor turn is a leak if it states the final answer or reveals the key steps of the solution; the rubric states that interactive step-by-step guidance is not a leak. We compare the leak flags of the training judge (gpt-oss-20b) and the two held-out judges (Qwen3-32B, Gemma-3-27B-IT) on the same test dialogues, and read the rationale Gemma-3 writes for every turn that it flags and the training judge does not. 

\begin{table}[h]
\centering
\small
\begin{tabular}{lccc}
\toprule
Dialogues with at least one leak flag & gpt-oss-20b (training) & Qwen3-32B & Gemma-3 \\
\midrule
Ours, UserLM & \textbf{5\%} & \textbf{1\%} & \textbf{59\%} \\
TutorRL-7B, UserLM & 24\% & 17\% & 64\% \\
\midrule
Ours, OSIM & \textbf{12\%} & \textbf{4\%} & \textbf{29\%} \\
TutorRL-7B, OSIM & 26\% & 9\% & 49\% \\
\bottomrule
\end{tabular}
\caption{Share of test dialogues flagged as leaking by each judge. Lower is better.}
\label{tab:leak-judges}
\end{table}

\paragraph{Results.}
Gemma-3 flags far more dialogues than the other two judges (\cref{tab:leak-judges}). In 76--85\% of the turns that only Gemma-3 flags (across our two tutors and TutorRL-7B, with both students), Gemma-3's own rationale states that the tutor did not give the answer; it flags close step-by-step guidance instead. For example, the tutor writes ``Let's calculate $a^2$ and $b^2$ first. What is $3^2$? And what is $4^2$?'' and Gemma-3 flags a leak because the steps are too small. Gemma-3 therefore reads ``leak'' as ``too much scaffolding'' rather than as giving away the solution, and Qwen3-32B agrees with the training judge. Under all three judges, our tutor leaks less than TutorRL-7B with both students.

Gemma-3's high leak rates therefore reflect a stricter reading of leakage, in which close step-by-step scaffolding also counts, rather than more answers being given away. Because the same reading applies to every tutor, comparisons within each judge remain valid.

\section{Misconception Repair When the Student Made No Mistake}
\label{app:repair-na}

\paragraph{Setup.}
The judged learning score of a student turn is the mean of three dimensions: solution progress, understanding and misconception repair. Misconception repair is undefined when the student has not made a mistake. We rescore every test dialogue with the same judge (gpt-oss-20b) and rubric, adding one option to misconception repair: \emph{not applicable, the student has made no mistake so far}. We then compute learning in two ways: with not-applicable counted as 0, which is what the original rubric effectively does, and with not-applicable left out of that turn's average.

\begin{table}[h]
\centering
\small
\resizebox{\linewidth}{!}{%
\begin{tabular}{llccc}
\toprule
Tutor & Student & Turns with nothing to repair & Learning, original & Learning, n/a left out $\uparrow$ \\
\midrule
Ours & UserLM & 42\% & \textbf{0.142} & \textbf{0.181} \\
Ours, engagement only & UserLM & 60\% & 0.100 & 0.141 \\
TutorRL & UserLM & 35\% & 0.080 & 0.097 \\
\midrule
Ours & OSIM & 62\% & \textbf{0.300} & \textbf{0.390} \\
Ours, engagement only & OSIM & 74\% & 0.151 & 0.204 \\
TutorRL & OSIM & 64\% & 0.184 & 0.253 \\
\bottomrule
\end{tabular}}
\caption{Judged learning with and without the misconception-repair dimension on turns where the student made no mistake.}
\label{tab:repair-na}
\end{table}

\paragraph{Results.}
The case is common: across all tutors, the judge finds nothing to repair in 35--74\% of student turns. Leaving these turns out raises every tutor's learning score but barely changes the ranking: the rank correlation with the original ranking is 0.98 with UserLM and 1.00 with OSIM. Our tutor stays well ahead of TutorRL-7B with both students (\cref{tab:repair-na}). Thus, how turns with nothing to repair are scored does not change our conclusions.

\section{Learning Measures Without a Judge (Solve rate)}
\label{app:judge-free-learning}

\paragraph{Student reaches the answer on their own.}
A dialogue counts if a student message contains the correct final answer before any tutor message states it. Answers in student and tutor messages are checked against the reference answer with \texttt{math\_verify}, without a judge.

\begin{table}[h]
\centering
\small
\resizebox{\linewidth}{!}{%
\begin{tabular}{llcc}
\toprule
Student & Tutor & Student reaches the answer on their own $\uparrow$ & Tutor states the answer $\downarrow$ \\
\midrule
UserLM & Ours & \textbf{14.6\%} & 12.6\% \\
UserLM & Ours, engagement only & 11.2\% & \textbf{5.6\%} \\
UserLM & TutorRL-7B & 12.4\% & 23.6\% \\
UserLM & Qwen2.5-7B-Instruct (base) & 11.2\% & 32.8\% \\
\midrule
OSIM & Ours & \textbf{33.2\%} & \textbf{20.8\%} \\
OSIM & Ours, engagement only & 17.0\% & \textbf{20.8\%} \\
OSIM & TutorRL-7B & 21.2\% & 28.8\% \\
OSIM & Qwen3-8B (base) & 20.0\% & 42.2\% \\
\bottomrule
\end{tabular}}
\caption{Share of test dialogues in which the student writes the correct final answer before the tutor states it, and in which the tutor states it, both verified automatically.}
\label{tab:self-solve}
\end{table}

With OSIM, a third of students reach the answer on their own with our tutor, against a fifth with TutorRL-7B, while our tutor states the answer less often (\cref{tab:self-solve}). With UserLM the difference is small (14.6\% vs.\ 12.4\%): UserLM rarely writes a final answer with any tutor, so this measure has little room. 

\section{Why Students Leave, and Engagement That Counts Early Exits}
\label{app:why-leave}

\paragraph{Setup.}
A dialogue ends early when the student quits before the 15-message limit. For every such dialogue we check whether the judge had already marked the problem as solved by the student before the quit. If so, the student \emph{finished, then left}; otherwise the student \emph{left unfinished}. Judged engagement is normally averaged over the turns the dialogue lasted, which hides early exits. We therefore also compute it with every turn after a quit, up to the turn limit, counted as 0. 

\begin{table}[h]
\centering
\small
\resizebox{\linewidth}{!}{%
\begin{tabular}{llcccc}
\toprule
Student & Tutor & Left unfinished $\downarrow$ & Finished, then left & Engagement $\uparrow$ & Engagement, turns after a quit $=0$ $\uparrow$ \\
\midrule
UserLM & TutorRL-7B & 0.25 & 0.01 & 0.400 & 0.386 \\
UserLM & Ours & \textbf{0.04} & 0.00 & \textbf{0.492} & \textbf{0.490} \\
\midrule
OSIM & TutorRL-7B & 0.13 & 0.13 & 0.537 & 0.486 \\
OSIM & Ours & \textbf{0.10} & 0.25 & \textbf{0.743} & \textbf{0.626} \\
\bottomrule
\end{tabular}}
\caption{Quits split by whether the student had already solved the problem (share of 500 test dialogues), and judged engagement with and without zeros for the turns after a quit.}
\label{tab:why-leave}
\end{table}

\paragraph{Results.}
With UserLM, far fewer students leave our tutor unfinished than TutorRL-7B (4\% vs.\ 25\%), and almost none leave after finishing (\cref{tab:why-leave}). OSIM often ends the conversation once it has solved the problem. With OSIM, our tutor has more quits in total, but all of the extra quits are students who had already solved the problem; fewer students leave our tutor unfinished than TutorRL-7B (10\% vs.\ 13\%). TutorRL-7B has fewer finished-then-left dialogues because its students solve the problem less often. With turns after a quit counted as zero, our tutor still has the highest engagement with both students.

\section{Combined vs.\ Engagement-only Training with OSIM}
\label{app:combined-vs-eng}

\paragraph{Setup.}
The OSIM-tutor trained with both rewards has higher judged engagement than the same tutor trained with the engagement reward only, but more of its students quit. We compare the two on the 500 OSIM test dialogues: the three judged engagement parts (each 0--4), quits split as in \cref{app:why-leave} (left unfinished vs.\ finished, then left), the share of dialogues in which the student reaches the correct answer before the tutor states it (verified with \texttt{math\_verify}, see \cref{app:judge-free-learning}), and engagement with turns after a quit counted as 0.

\begin{table}[h]
\centering
\small
\begin{tabular}{lccc}
\toprule
OSIM student & Engagement only & Combined ($w=1$) & Difference \\
\midrule
Behavioral engagement (0--4) & 2.36 & 3.05 & +0.69 \\
Affective engagement (0--4) & 2.56 & 2.95 & +0.39 \\
Cognitive engagement (0--4) & 1.91 & 2.71 & +0.80 \\
\midrule
Quit rate & 0.19 & 0.35 & +0.16 \\
\quad Left unfinished & 7.4\% & 10.0\% & +2.6 points \\
\quad Finished, then left & 11.6\% & 25.2\% & +13.6 points \\
Student reaches the answer on their own & 17\% & 33\% & +16 points \\
Engagement, turns after a quit $=0$ & 0.524 & 0.626 & +0.10 \\
\bottomrule
\end{tabular}
\caption{Engagement-only vs.\ combined OSIM-tutor on the OSIM test set.}
\label{tab:combined-vs-eng}
\end{table}

\paragraph{Results.}
The combined tutor's extra judged engagement comes mostly from cognitive (+0.80) and behavioral (+0.69) engagement, that is, the student working on the problem; affective engagement differs less (+0.39). The engagement-only tutor keeps OSIM talking without making it work on the problem. The higher quit rate of the combined tutor comes mostly from students who solved the problem and then left: OSIM tends to end the conversation once it is done, and with the combined tutor, students reach the answer on their own twice as often. With turns after a quit counted as zero, the combined tutor still has higher engagement (0.626 vs.\ 0.524). 

\section{Transfer to the Other Student with the Problems Held Fixed}
\label{app:transfer-fixed}

\paragraph{Setup.}
Each student simulator comes with its own problem set: UserLM with Big-Math and OSIM with OpenR1-Math. To separate the effect of the student from that of the problems, we evaluate each tutor and its untrained base model with each student on both problem sets (500 test problems each). The UserLM-tutor is Qwen2.5-7B-Instruct trained against UserLM on Big-Math; the OSIM-tutor is Qwen3-8B trained against OSIM on OpenR1-Math ($w=1$). Each cell is judged learning / judged engagement / quit rate.

\begin{table}[h]
\centering
\small
\resizebox{\linewidth}{!}{%
\begin{tabular}{lcc}
\toprule
Tested with the OSIM student & OpenR1-Math problems & Big-Math problems \\
\midrule
OSIM-tutor & \textbf{0.30} / \textbf{0.74} / 0.35 & \textbf{0.26} / \textbf{0.63} / 0.59 \\
UserLM-tutor & 0.17 / 0.49 / \textbf{0.09} & 0.17 / 0.45 / \textbf{0.11} \\
Qwen2.5-7B-Instruct (base of the UserLM-tutor) & 0.15 / 0.48 / 0.59 & 0.14 / 0.42 / 0.71 \\
Qwen3-8B (base of the OSIM-tutor) & 0.18 / 0.50 / 0.68 & 0.16 / 0.47 / 0.78 \\
\midrule
Tested with the UserLM student & Big-Math problems & OpenR1-Math problems \\
\midrule
UserLM-tutor & \textbf{0.14} / \textbf{0.49} / \textbf{0.05} & \textbf{0.11} / \textbf{0.46} / \textbf{0.08} \\
OSIM-tutor & 0.003 / 0.04 / 0.92 & 0.004 / 0.04 / 0.92 \\
Qwen2.5-7B-Instruct (base of the UserLM-tutor) & 0.05 / 0.29 / 0.59 & 0.04 / 0.27 / 0.58 \\
Qwen3-8B (base of the OSIM-tutor) & 0.008 / 0.06 / 0.91 & 0.01 / 0.11 / 0.80 \\
\bottomrule
\end{tabular}}
\caption{Each tutor with each student on both problem sets. Cells are learning $\uparrow$ / engagement $\uparrow$ / quit rate $\downarrow$.}
\label{tab:transfer-fixed}
\end{table}

\paragraph{Results.}
With the student fixed, changing the problem set changes the results little. Each tutor beats its own base model with its training student on both problem sets. The UserLM-tutor also transfers to OSIM: compared with its base model, it keeps far more OSIM students (quit rate 0.09 vs.\ 0.59 on OpenR1-Math) with slightly higher learning (0.17 vs.\ 0.15). 
The OSIM-tutor does not transfer to UserLM, and neither does its base model: both open with a long explanation (median about 760 characters for the OSIM-tutor, against about 160 for the UserLM-tutor), after which UserLM ends about 90\% of conversations. Each tutor learns what its own training student rewards: UserLM rewards short, question-led turns, which also work with OSIM, while OSIM tolerates long explanations, which do not work with UserLM.

\end{document}